%% file: main.tex
\documentclass[]{academic_template}
\input{academic_template_html}
\input{paper_layout}

\title{\texorpdfstring{\raisebox{-.17\height}{\includegraphics[height=1.25em]{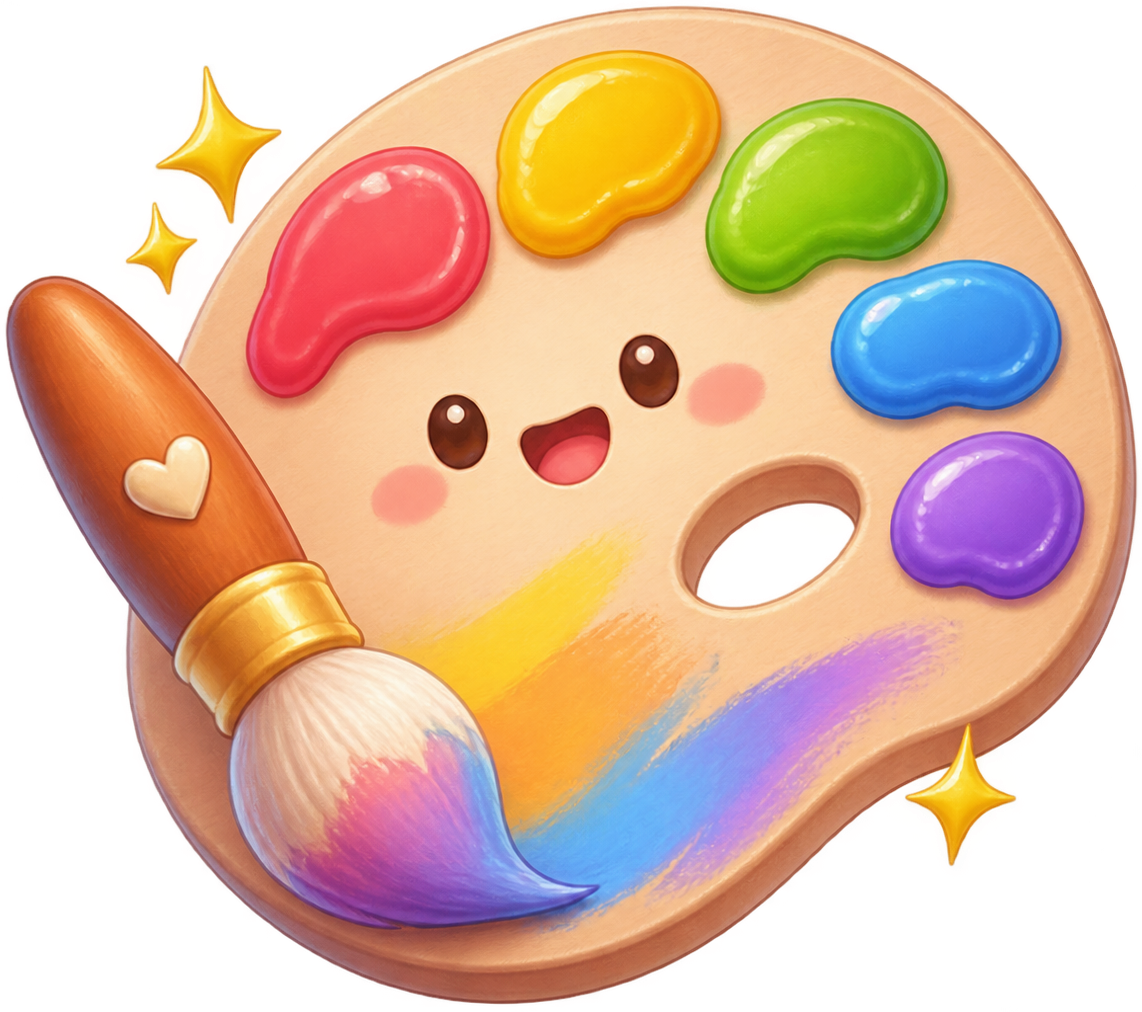}}\,C\textsuperscript{3}-Edit}{C3-Edit}: Rethinking Complex Instruction-Guided Image~Editing across Scenes, Constraints, and Compositions}
\input{sections/abstract}
\date{\today}
\checkdata[Code]{\url{https://github.com/VisionXLab/C3-Edit}}
\checkdata[Hugging Face]{\url{https://huggingface.co/datasets/VisionXLab/C3-Edit}}
\hypersetup{pdftitle={C³-Edit: Rethinking Complex Instruction-Guided Image Editing across Scenes, Constraints, and Compositions}}

\author[1,*]{Peiyuan Zhang}
\author[2,*]{Qiuwei Ren}
\author[1,*]{Xueying Li}
\author[1]{Yibo Wang}
\author[1]{Wenhui Jin}
\author[3]{Hongbo Liu}
\author[1]{Ningjing Liu}
\author[1]{Xiangyu Zhao}
\author[4]{Pengfei Chen}
\author[5]{Yu Tian}
\author[6]{Shaofeng Zhang}
\author[1]{Zhihang Zhong}
\author[1, \mbox{\Letter}]{Xue Yang}

\affiliation[1]{Shanghai Jiao Tong University}
\affiliation[2]{Wuhan University}
\affiliation[3]{Tongji University}
\affiliation[4]{Huawei Technologies Ltd.}
\affiliation[5]{360 Security Capability Center}
\affiliation[6]{University of Science and Technology of China}

\contribution[*]{Core student contributors}
\contribution[\mbox{\Letter}]{Corresponding author}

\begin{document}
\maketitlewithteaser{%
  \includegraphics[width=\linewidth]{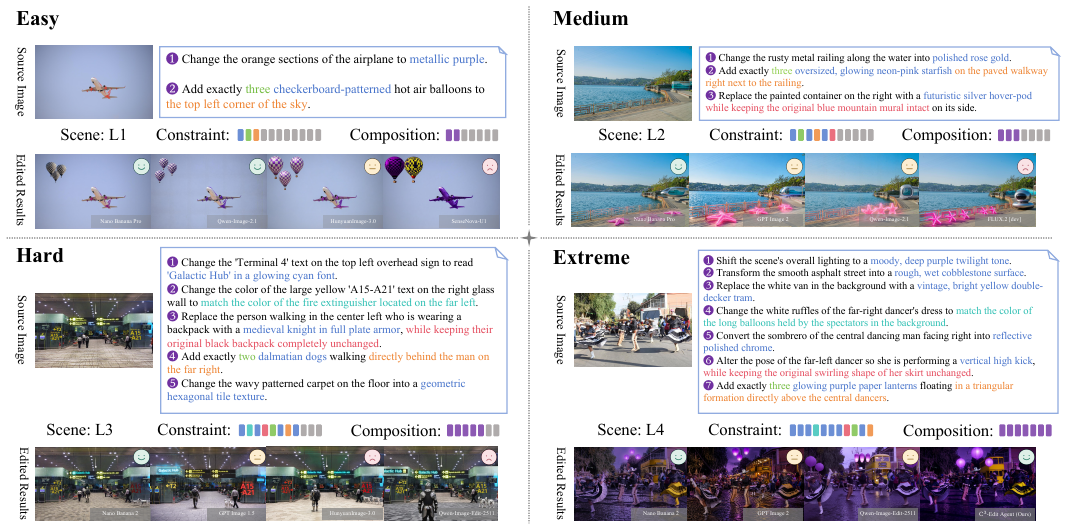}
  \caption{Examples on C\textsuperscript{3}-Edit Bench across four difficulty levels (Easy to Extreme), illustrating the limitations of current methods.}
  \label{fig:teaser}%
}

\Needspace{6\baselineskip}
\input{sections/1_intro}
\input{sections/2_related_work}
\input{sections/3_method}
\input{sections/4_experiment}

\FloatBarrier
\Needspace{18\baselineskip}
\input{sections/5_conclusion}

\Needspace{8\baselineskip}
\phantomsection
\addcontentsline{toc}{section}{References}
\bibliographystyle{plainnat}
\bibliography{main}

\phantomsection
\beginappendix
\iflatexml\else\suppressfloats[t]\fi % Keep the Appendix heading at the top of its opening page.
\setcounter{section}{0}
\input{sections/appendix}

\end{document}

%% file: academic_template_html.tex
\IfFileExists{latexml.sty}{\usepackage{latexml}}{%
  \ifdefined\iflatexml\else\newif\iflatexml\fi
}
\providecommand{\printprojectlinks}{}
\iflatexml
  \usepackage{authblk}
  \usepackage{hyperref}
  \makeatletter
  \newcount\vxl@nextlabel
  \def\vxl@getlabel#1{\vxl@labelhead#1\vxl@end}
  \def\vxl@labelhead#1#2\vxl@end{%
    \ifcsname vxl@label@\detokenize{#1#2}\endcsname\else
      \global\advance\vxl@nextlabel by 1
      \expandafter\xdef\csname vxl@label@\detokenize{#1#2}\endcsname{vxl\the\vxl@nextlabel}%
    \fi
    \edef\vxl@resolved{\csname vxl@label@\detokenize{#1#2}\endcsname}%
  }
  \def\vxl@stop{\vxl@stop}
  \def\vxl@parselabel#1,{%
    \def\vxl@item{#1}%
    \ifx\vxl@item\vxl@stop
      \let\vxl@next\relax
    \else
      \if\relax\detokenize{#1}\relax\else
        \vxl@getlabel{#1}%
        \ifx\vxl@converted\@empty
          \edef\vxl@converted{\vxl@resolved}%
        \else
          \edef\vxl@converted{\vxl@converted,\vxl@resolved}%
        \fi
      \fi
      \let\vxl@next\vxl@parselabel
    \fi
    \vxl@next
  }
  \def\vxl@convertlabels#1{%
    \def\vxl@converted{}%
    \vxl@parselabel#1,\vxl@stop,
  }
  \let\vxl@nativeauthor\author
  \newcommand{\vxl@htmlauthor}[2][]{%
    \vxl@convertlabels{#1}%
    \expandafter\vxl@nativeauthor\expandafter[\vxl@converted]{#2}%
  }
  \let\author\vxl@htmlauthor
  \renewcommand{\affiliation}[2][]{%
    \vxl@convertlabels{#1}%
    \ifx\vxl@converted\@empty
      \affil{#2}%
    \else
      \expandafter\affil\expandafter[\vxl@converted]{#2}%
    \fi
  }

  \def\vxl@htmlinfo{}
  \providecommand{\contribution}{}
  \renewcommand{\contribution}[2][]{%
    \if\relax\detokenize{#1}\relax
      \g@addto@macro\vxl@htmlinfo{\par\noindent\emph{#2}\\\par}%
    \else
      \vxl@convertlabels{#1}%
      \expandafter\affil\expandafter[\vxl@converted]{\emph{#2}}%
    \fi
  }
  \providecommand{\checkdata}{}
  \renewcommand{\checkdata}[2][]{%
    \g@addto@macro\vxl@htmlinfo{\par\noindent\textbf{#1:} #2\\\par}%
  }

  \date{}
  \renewcommand{\printprojectlinks}{%
    \vxl@htmlinfo
    \global\let\vxl@htmlinfo\@empty
  }

  \providecommand{\setthemecolor}[1]{}
  \providecommand{\setsectionfont}[1]{}
  \providecommand{\setsubsectionfont}[1]{}
  \providecommand{\setsectionlinecolor}[1]{}
  \providecommand{\setsectionlinethickness}[1]{}
  \providecommand{\settitlefont}[1]{}
  \providecommand{\setabstractfont}[1]{}
  \providecommand{\setabstractframecolor}[1]{}
  \providecommand{\setabstractbgcolor}[1]{}
  \providecommand{\setlogoheight}[1]{}
  \providecommand{\setlogospacing}[1]{}
  \providecommand{\setlogotolineshift}[1]{}
  \providecommand{\settoprulethickness}[1]{}
  \providecommand{\setbottomrulethickness}[1]{}
  \providecommand{\settitlerulethickness}[1]{}

  \providecommand{\sectionformatnoline}{}
  \providecommand{\sectionformatwithline}{}

  \providecommand{\abstractboxon}{}

  \providecommand{\setsjtublue}{}
  \providecommand{\themeblue}[1]{\textbf{#1}}
  
  \providecommand{\beginappendix}{%
    \appendix
    \section*{Appendix}
    \setcounter{section}{1}%
    \renewcommand{\thesubsection}{\Alph{section}.\arabic{subsection}}%
  }
  \makeatother
\fi

%% file: paper_layout.tex
\usepackage{graphicx,xcolor,booktabs,multirow,caption,subcaption,hyperref,natbib,placeins}
\usepackage{tabularx}
\providecolor{themecolor}{HTML}{2E5AA8}
\usepackage[T1]{fontenc}
\usepackage{lmodern}
\usepackage{amsmath,amssymb,array,makecell,colortbl,wasysym,marvosym}
\usepackage{float,needspace,xspace,xurl,adjustbox}
\ifdefined\fi
\setlogoheight{14mm}
\setlogospacing{5mm}
\setsjtublue
\setlogotolineshift{5mm}
\settoprulethickness{2.5pt}
\setbottomrulethickness{1.5pt}
\abstractboxon
\setabstractframecolor{gray}
\setabstractbgcolor{gray!10}
\newcommand{\eg}{\emph{e.g.}\xspace}

\definecolor{checkgreen}{RGB}{34,139,34}
\definecolor{crossred}{RGB}{200,70,70}
\newcommand{\cmark}{\textcolor{checkgreen}{\ensuremath{\checkmark}}}
\newcommand{\xmark}{\textcolor{crossred}{\ensuremath{\times}}}
\newcommand{\fullm}{\CIRCLE}
\newcommand{\partm}{\LEFTcircle}
\newcommand{\emptym}{\Circle}
\definecolor{rankfirst}{RGB}{194,34,40}
\definecolor{ranksecond}{RGB}{26,92,171}
\definecolor{rankthird}{RGB}{38,128,63}
\newcommand{\first}[1]{{\bfseries\color{rankfirst}#1}}
\newcommand{\second}[1]{{\bfseries\color{ranksecond}#1}}
\newcommand{\third}[1]{{\bfseries\color{rankthird}#1}}
\definecolor{tblhead}{RGB}{238,243,249}
\colorlet{promptblue}{themecolor!86!black}
\iflatexml\else
  \pretocmd{\section}{\Needspace{4.7\baselineskip}}{}{}
  \pretocmd{\subsection}{\Needspace{3.9\baselineskip}}{}{}
\fi

\makeatletter
\newcommand{\paper@coverfigure}{}
\newcommand{\paper@installcover}{%
  \patchcmd{\mymaketitle}{\if@abstractbox}{\paper@coverfigure\if@abstractbox}
    {}{\PackageError{paper-layout}{Cannot locate the lab template abstract}{Check the title layout in academic_template.cls.}}
  \patchcmd{\mymaketitle}{\thispagestyle{firststyle}}{}
    {}{\PackageError{paper-layout}{Cannot locate the lab title page style}{Check the title layout in academic_template.cls.}}}
\newcommand{\maketitlewithteaser}[1]{%
  \iflatexml
    \maketitle\printprojectlinks
    \begin{figure}\centering #1\end{figure}%
  \else
    \def\paper@coverfigure{%
      \par\noindent\begin{minipage}{\linewidth}%
        \captionsetup{type=figure}\centering #1%
      \end{minipage}\par\vspace{9pt}%
      \tcbset{breakable}}% Allow a long author list to share page one with the abstract.%
    \thispagestyle{firststyle}\maketitle\printprojectlinks
  \fi}
\newcommand{\paper@topfloat}[2]{%
  \ifboolexpr{test {\ifstrequal{#2}{!htbp}} or test {\ifstrequal{#2}{H}}}
    {#1[tp]}{#1[#2]}}
\iflatexml\else
  \paper@installcover
  \let\paper@figure\figure
  \let\paper@table\table
  \renewcommand{\figure}[1][tp]{\paper@topfloat{\paper@figure}{#1}}
  \renewcommand{\table}[1][tp]{\paper@topfloat{\paper@table}{#1}}
\fi
\makeatother

\newif\ifcompactprompt
\newcommand{\promptspacing}[2]{\ifcompactprompt#2\else#1\fi}
\newcommand{\promptpagebreak}{\iflatexml\else\tcbbreak\fi}

\newcommand{\psec}[1]{\par\vspace{\promptspacing{3pt}{2pt}}{\bfseries\color{promptblue}#1}\par\nobreak}
\newcommand{\ph}[1]{{\bfseries #1}}
\newcommand{\PromptItem}[3]{\par\begingroup\setlength{\parskip}{\promptspacing{.6pt}{.2pt}}\leftskip=#1\relax\hangindent=1.25em\hangafter=1\noindent\makebox[1.25em][l]{#2}#3\par\endgroup}
\newenvironment{PromptJSON}{\par\vspace{2pt}\begingroup\sffamily\fontsize{8.5}{\promptspacing{10.2}{9.0}}\selectfont\setlength{\parskip}{0pt}}{\par\endgroup}
\newcommand{\PromptCodeLine}[2]{\begingroup\leftskip=#1em\relax\hangindent=.8em\hangafter=1\noindent #2\par\endgroup}
\iflatexml
  \newenvironment{paperprompt}[4][]{\begin{figure}\caption{#3}\label{#4}\par\textbf{#2}\par}{\end{figure}}
\else
  \newenvironment{paperprompt}[4][]{%
    \ifstrequal{#1}{compact}{\compactprompttrue}{}%
    \def\paperpromptcaption{#3}%
    \def\paperpromptlabel{#4}%
    \par\Needspace{10\baselineskip}%
    
    \begin{tcolorbox}[enhanced,breakable,enlargepage flexible=10pt,title={#2},title after break={#2 (continued)},
      colback=themecolor!3!white,colframe=promptblue,colbacktitle=promptblue,
      boxrule=.5pt,arc=1mm,left=2.8mm,right=2.8mm,top=2mm,bottom=2mm,
      fonttitle=\sffamily\bfseries\small,fontupper=\sffamily\fontsize{8.7}{\promptspacing{10.6}{9.8}}\selectfont,
      before skip=3pt,after skip=9pt]%
    \setlength{\parskip}{\promptspacing{1.6pt}{.35pt}}\setlength{\parindent}{0pt}\raggedright
  }{%
    \end{tcolorbox}%
    \begingroup
    \captionsetup{type=figure,justification=centering,singlelinecheck=false}%
    \caption{\paperpromptcaption}%
    \label{\paperpromptlabel}%
    \endgroup
    }
\fi

%% file: sections/abstract.tex
\abstract{
Despite rapid progress in instruction-guided image editing, reliably executing complex edits remains challenging. Existing benchmarks offer only a fragmented view of editing complexity, failing to systematically characterize the factors governing real-world difficulty. To bridge this gap, we present \textbf{C\textsuperscript{3}-Edit Bench}, grounded in three complementary dimensions: s\textbf{C}ene complexity, fine-grained \textbf{C}onstraints, and operation \textbf{C}ompositions. It comprises 1,300 carefully curated tasks across four difficulty tiers and combines atomic checklist verification for instruction following with region-decoupled visual consistency assessment for target attribute preservation and non-target consistency. Extensive evaluations of existing editing approaches reveal their persistent limitations in complete instruction execution and uninstructed content preservation; even the top-performing model, GPT Image 2, fully satisfies only 41.38\% of Extreme tasks. To address these limitations, we propose \textbf{C\textsuperscript{3}-Edit Agent}, a training-free framework integrating multi-strategy exploration, verifiable progressive refinement, and source-pixel anchoring. Across all 21 evaluated approaches, our agent achieves competitive overall strict instruction accuracy and the highest non-target consistency (31.50 dB PSNR, 0.9046 SSIM). Together, our benchmark and agent establish a solid foundation for more comprehensive evaluation and reliable execution of complex image editing.
}

%% file: sections/1_intro.tex
\section{Introduction}
\label{sec:intro}

Instruction-guided image editing has advanced rapidly with multimodal generative models~\cite{brooks2023instructpix2pix,sheynin2024emu,liu2025step1x,deng2025emerging,blackForestLabsFlux2}, achieving impressive success in straightforward, isolated edits such as object replacement or style transfer. Yet practical creative workflows demand far greater sophistication: users frequently require multifaceted manipulations in cluttered scenes, orchestrating multiple cascading operations under fine-grained spatial and contextual constraints. Reliably executing such compound, heavily constrained instructions remains a formidable challenge, revealing a significant gap between simple tasks and real-world creative utility (Fig.\ref{fig:teaser}).

Evaluating this capability raises a fundamental question: \textit{what makes an image editing task complex?} While early benchmarks such as MagicBrush~\cite{zhang2023magicbrush} and GEdit-Bench~\cite{liu2025step1x} focus on atomic edits, recent efforts still offer limited coverage (Tab.~\ref{tab:benchmark_comparison}): Complex-Edit~\cite{yang2025complexedit} and ComplexBench-Edit~\cite{wang2025complexbench} formulate complexity through multi-step instruction composition, whereas CompBench~\cite{jia2026compbench} emphasizes environmental clutter and spatial reasoning. Lacking a principled definition, they capture only isolated facets. In reality, editing complexity emerges not from a single axis, but from the compounded interplay of multiple factors.

To answer this question, we rethink the complexity of image editing from first principles. We argue that real-world difficulty fundamentally stems from three complementary sources: the visual environment of the source image, the fine-grained specifications of desired outcomes, and the compositional scaling across multiple operations. Grounded in this insight, we introduce \textbf{C\textsuperscript{3}-Edit Bench}, where C\textsuperscript{3} stands for s\textbf{C}ene, \textbf{C}onstraint, and \textbf{C}omposition. The benchmark comprises 1,300 carefully curated samples systematically stratified across four difficulty tiers (Easy to Extreme). By unifying these three axes into an interdependent framework, C\textsuperscript{3}-Edit Bench moves beyond fragmented evaluations to establish the first holistic testbed that captures how difficulty truly compounds in complex image editing.

Our evaluation protocol centers on \textbf{instruction following} and \textbf{visual consistency}, both challenging to assess accurately in complex editing. For instruction following, holistic MLLM scoring~\cite{wang2023imagen,liu2025step1x} often overlooks sub-goal omissions in compound instructions; we instead adopt an atomic, verifiable checklist for fine-grained assessment. Meanwhile, visual consistency requires balancing target plasticity with non-target invariance: edited regions must preserve uninstructed attributes while surrounding content remains unchanged. Yet existing MLLM judges~\cite{ku2024viescore,zhao2026trust,zhang2026firm} miss subtle discrepancies, whereas pixel metrics~\cite{brooks2023instructpix2pix,ju2024pnp,ma2024i2ebench} lack semantic understanding. We thus propose a region-decoupled strategy decomposing visual consistency into \textbf{target attribute preservation} and \textbf{non-target consistency}, thereby combining the high-level semantic reasoning of MLLMs with the rigorous precision of deterministic metrics.

Beyond evaluation, we seek to improve instruction following and visual consistency in complex image editing, where cluttered scenes, multiple operations, and fine-grained constraints expose two recurring failure modes: \textit{Incomplete Execution}, where editors fail to jointly satisfy interacting requirements, and \textit{Content Drift}, where multi-target edits disrupt unrelated content. To address them, we present \textbf{C\textsuperscript{3}-Edit Agent}, a training-free framework integrating three components: (1) \textbf{Multi-Strategy Exploration} employs complementary execution strategies and selects candidates via checklist-based verification; (2) \textbf{Verifiable Progressive Refinement} uses verification feedback to expand the candidate pool and guide targeted local repairs while preserving satisfied requirements; and (3) \textbf{Source-Pixel Anchoring} restores source pixels outside localized edit regions to improve pixel-level consistency while retaining requested modifications.

\input{tables/bench_comparision}

Extensive evaluations of \textbf{21 image editing approaches} reveal that jointly executing multiple operations under fine-grained constraints in complex scenes remains challenging. On Extreme tasks, GPT Image 2 satisfies 87.28\% of atomic operations yet fully completes only 41.38\% of instructions, showing that high average satisfaction does not ensure reliable full-task execution. From Easy to Extreme, its target attribute preservation drops from 4.18 to 2.80 and non-target SSIM from 0.8608 to 0.4531, exposing sharp consistency degradation as complexity grows. In contrast, C\textsuperscript{3}-Edit Agent achieves competitive overall instruction following (47.34\% SIA) and the highest non-target consistency (31.50 dB PSNR, 0.9046 SSIM), offering a viable solution for robust complex editing. Our main contributions are as follows:

\begin{itemize}
  \item We introduce \textbf{C\textsuperscript{3}-Edit Bench} with 1,300 carefully curated tasks spanning four difficulty tiers, grounded in the first systematic definition of image editing complexity across s\textbf{C}ene, \textbf{C}onstraint, and \textbf{C}omposition.
  \item  We design an evaluation protocol combining atomic checklist verification for instruction following with region-decoupled visual consistency assessment for \textbf{target attribute preservation} and \textbf{non-target consistency}.
  \item We propose \textbf{C\textsuperscript{3}-Edit Agent}, a training-free framework integrating multi-strategy exploration, verifiable progressive refinement, and source-pixel anchoring to improve complex instruction execution and content preservation.
  \item We conduct a comprehensive evaluation of \textbf{21 image editing approaches}, revealing key challenges in complex image editing scenarios and offering valuable insights for developing more reliable image editors.
\end{itemize}

%% file: tables/bench_comparision.tex
% The PDF places Table 1 and Figure 2 in equal-width panels.
% HTML uses the two native floats with the same captions and data.
\iflatexml
  \begin{table}\centering
\else
  \begin{figure}[tp]
  \centering
  \begin{minipage}[t]{.485\linewidth}
  \vspace{0pt}\centering
  \captionsetup{type=table}
\fi
    \caption{Comparison of existing image editing benchmarks.
    \fullm: Full support. \partm: Partial support. \emptym: Not supported.}
    \label{tab:benchmark_comparison}

    \small
    \iflatexml\else\renewcommand{\bffont}{\fontsize{7.8}{9.0}\selectfont}\fi
    \setlength{\tabcolsep}{1.8pt}
    \renewcommand{\arraystretch}{1.42}

    \resizebox{\linewidth}{!}{%
    \begin{tabular}{@{}lcccccc@{}}
        \toprule

        \multirow[c]{2}{*}[-1.6ex]{\textbf{Benchmarks}}
        & \multicolumn{3}{c}{\textbf{Evaluation Scale}}
        & \multicolumn{3}{c}{\textbf{Complexity Coverage}} \\

        \cmidrule(lr){2-4}
        \cmidrule(lr){5-7}

        & \textbf{Samples}
        & \makecell[c]{\textbf{Operation}\\\textbf{Types}}
        & \makecell[c]{\textbf{Evaluated}\\\textbf{Models}}
        & \textbf{Scene}
        & \textbf{Constraint}
        & \textbf{Composition} \\

        \midrule

        MagicBrush~\cite{zhang2023magicbrush}       & 1,053 & 7  & 9  & \emptym & \emptym & \emptym \\
        I$^2$EBench~\cite{ma2024i2ebench}           & 2,217 & 16 & 8  & \emptym & \emptym & \emptym \\
        GEdit-Bench~\cite{liu2025step1x}            & 606  & 11 & 8  & \emptym & \emptym & \emptym \\
        Complex-Edit~\cite{yang2025complexedit}     & 1,062 & 24 & 5  & \emptym & \emptym & \fullm \\
        CompBench~\cite{jia2026compbench}           & 3,481 & 9  & 16 & \fullm & \partm & \emptym \\
        ComplexBench-Edit~\cite{wang2025complexbench} & 763 & 10 & 12 & \emptym & \emptym & \fullm \\

        \midrule

        \rowcolor{blue!5}
        \textbf{C\textsuperscript{3}-Edit Bench (Ours)}
        & 1,300
        & 17
        & 21
        & \fullm & \fullm & \fullm \\

        \bottomrule
    \end{tabular}%
    }
\iflatexml
  \end{table}
  \begin{figure}\centering
\else
  \end{minipage}\hfill
  \begin{minipage}[t]{.485\linewidth}
  \vspace{0pt}\centering
  \captionsetup{type=figure}
\fi
    \includegraphics[width=\linewidth]{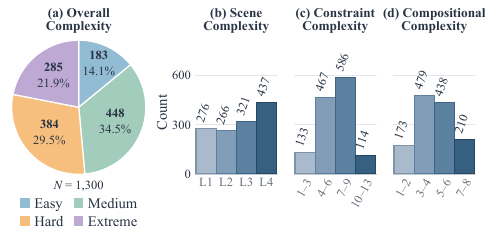}
    \caption{
    Sample distributions of C\textsuperscript{3}-Edit Bench across (a) difficulty tier, (b) scene level, (c) constraint count, and (d) operation count.
    }
    \label{fig:dataset-distribution}
\iflatexml
  \end{figure}
\else
  \end{minipage}
  \end{figure}
\fi

%% file: sections/2_related_work.tex
\section{Related Work}
\label{sec:related_work}

\subsection{Image Editing Methods}

Diffusion models have substantially advanced image editing by providing powerful generative priors and flexible conditioning mechanisms. Early approaches, such as SDEdit~\cite{meng2021sdedit} and Prompt-to-Prompt~\cite{hertz2022prompt}, enabled text-guided manipulation with improved structural and semantic control. Building on these advances, instruction-guided editing has emerged as a more intuitive paradigm. InstructPix2Pix~\cite{brooks2023instructpix2pix} pioneered direct instruction-based editing, while MagicBrush~\cite{zhang2023magicbrush} introduced human-annotated multi-turn editing data. Emu Edit~\cite{sheynin2024emu} and AnyEdit~\cite{yu2025anyedit} further extended editing capabilities across diverse tasks, while Step1X-Edit~\cite{liu2025step1x} enhanced instruction understanding through multimodal language models. More recently, a growing body of work has explored agentic approaches to image editing, incorporating planning, tool use, and iterative refinement~\cite{zeng2026mira,shen2026imagagent,zhang2026intentedit,li2025editthinker,yang2026reasoning}. Nevertheless, handling complex scenes, satisfying fine-grained constraints, and executing compositional editing operations while preserving non-target content remain challenging. 

\subsection{Image Editing Benchmarks}

Instruction-guided image editing benchmarks have evolved toward more realistic and reasoning-intensive evaluation. MagicBrush~\cite{zhang2023magicbrush} provides human-annotated real-image edits in single- and multi-turn settings, while I$^2$EBench~\cite{ma2024i2ebench} assesses editing quality across 16 human-aligned dimensions. GEdit-Bench~\cite{liu2025step1x} focuses on real-world instructions, and RISEBench~\cite{zhao2026envisioning,yang2026reasoning} explores reasoning-intensive editing. Recently, several benchmarks have begun investigating challenging editing scenarios. Complex-Edit~\cite{yang2025complexedit} constructs compound instructions by combining atomic editing operations; ComplexBench-Edit~\cite{wang2025complexbench} explores parallel and chain dependencies; whereas CompBench~\cite{jia2026compbench} emphasizes complex environments and spatial reasoning. Nevertheless, existing benchmarks lack a principled definition of image-editing complexity, offering only a fragmented view that overlooks how scene context, fine-grained constraints, and compositional operations jointly shape task difficulty. Consequently, these limitations highlight the pressing need for a unified benchmark that systematically captures the complexity of image editing and evaluates model capabilities.

%% file: sections/3_method.tex
\section{\texorpdfstring{C\textsuperscript{3}-Edit Bench}{C3-Edit Bench}}
\label{sec:method_bench}

\begin{figure}[!htbp]
  \centering
  \includegraphics[width=\textwidth]{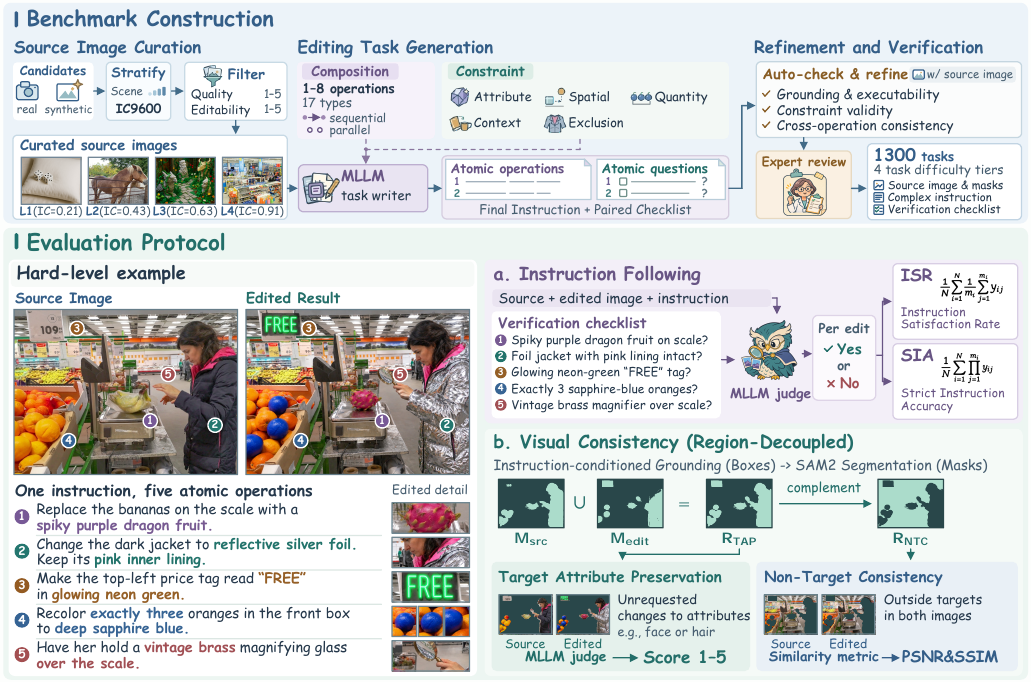}
  \caption{
      Overview of C\textsuperscript{3}-Edit Bench.
      \textbf{Top:} The data construction pipeline spans from source image curation and editing task generation to final refinement and verification.
      \textbf{Bottom:} The evaluation protocol jointly evaluates checklist-based instruction following measured by ISR and SIA, target attribute preservation evaluated by an MLLM judge, and non-target consistency quantified with PSNR and SSIM.
  }
  \label{fig:c3edit_main}
\end{figure}

\subsection{Complexity Definition}

We characterize image-editing task complexity along three complementary dimensions: scene complexity, constraint complexity, and compositional complexity. Together, these factors capture the inherent difficulty of the source image, the execution difficulty of individual editing operations, and the challenge of combining multiple operations.

\noindent\textbf{Scene Complexity.}
Scene complexity measures the visual richness and structural intricacy of the source image. We employ the IC9600~\cite{feng2022ic9600} model to quantify image complexity and categorize source images into four levels (L1--L4).

\noindent\textbf{Constraint Complexity.}
Constraint complexity measures the added difficulty of fine-grained outcome specifications on atomic operations. We consider five types: attribute, spatial, quantity, context, and exclusion. Only non-trivial constraints that increase execution difficulty are retained.

\noindent\textbf{Compositional Complexity.}
Compositional complexity captures the difficulty of combining multiple atomic editing operations. Each instruction comprises 1--8 atomic operations spanning 17 types across four categories: existence, attribute, spatial, and global. These operations follow sequential or parallel configurations, corresponding to dependent or independent editing steps, respectively.

\noindent\textbf{Task Difficulty.}
We quantify the overall difficulty of each task by combining its scene, constraint, and compositional complexity into a difficulty score (DS), defined as:
\begin{equation}
\label{eq:difficulty-score}
\mathrm{DS} =
\left(\sum_{i=1}^{O} (1 + 0.5c_i)\right)
\cdot
\left(1 + 0.5(S-1)\right),
\end{equation}
where $O$ denotes the number of atomic operations, $c_i$ the number of meaningful constraints for the $i$-th operation, and $S \in \{1,2,3,4\}$ the scene complexity level. Based on DS, samples are categorized into four difficulty levels: Easy, Medium, Hard, and Extreme. See the Appendix for details.

\subsection{Benchmark Construction}
\label{sec:benchmark-construction}

The benchmark's data distributions are summarized in Fig.~\ref{fig:dataset-distribution}, and our construction pipeline is illustrated in Fig.~\ref{fig:c3edit_main}.

\noindent\textbf{Source Image Curation.}
We construct C\textsuperscript{3}-Edit Bench from a diverse collection of real-world and synthetic images to cover a broad spectrum of visual scenes. Specifically, we collect images from MS COCO~\cite{lin2014microsoft}, OpenImages~\cite{kuznetsova2020open}, Unsplash~\cite{unsplashDataset}, DOCCI~\cite{onoe2024docci}, and SA-1B~\cite{kirillov2023segment}, alongside synthetic images from ShareGPT-4o-Image~\cite{chen2025sharegpt} and OpenGPT-4o-Image~\cite{chen2025opengpt}. We first filter out corrupted images and retain those with a minimum dimension of 512 pixels and an aspect ratio between 0.5 and 2.0. Candidate images are then evaluated using IC9600~\cite{feng2022ic9600} and stratified into the four predefined scene complexity levels. We further employ Gemini 3 Flash~\cite{google2025gemini3flash} to assess both visual quality and editability on a 1--5 scale, retaining only images that satisfy strict quality thresholds. For selected images with localized blur, we apply Nano Banana 2~\cite{googleNanoBanana} for restoration to ensure visual fidelity.

\noindent\textbf{Editing Task Generation.}
For each source image, we employ Gemini 3.1 Pro~\cite{google2026gemini31pro} to construct a complex editing task by randomly sampling 1–8 atomic operations from our 17 operation types. Each atomic edit incorporates non-trivial constraints (\eg, unusual attributes or relative spatial layouts) to enforce challenging, non-intuitive outcomes rather than predictable defaults. For deterministic evaluation, the model pairs each operation with a binary Yes/No verification question, forming a fine-grained checklist. Finally, these atomic operations are synthesized into a single, coherent natural-language instruction.

\noindent\textbf{Refinement and Verification.}
We ensure benchmark reliability through automated refinement followed by expert verification. Gemini 3.1 Pro inspects and conservatively repairs candidate tasks across three dimensions: (1) \textit{Grounding and Executability}, verifying target existence and physical plausibility; (2) \textit{Constraint Validity}, ensuring constraints specify non-trivial editing outcomes rather than target identification while correcting mislabeled types; and (3) \textit{Cross-Operation Consistency}, eliminating redundant or conflicting edits. Human experts then thoroughly review all instructions, checklists, and images. The resulting benchmark comprises 1,300 high-quality samples spanning diverse scene complexities, fine-grained constraints, and compositional edits.

\begin{figure}[!htbp]
  \centering
  \includegraphics[width=.82\linewidth]{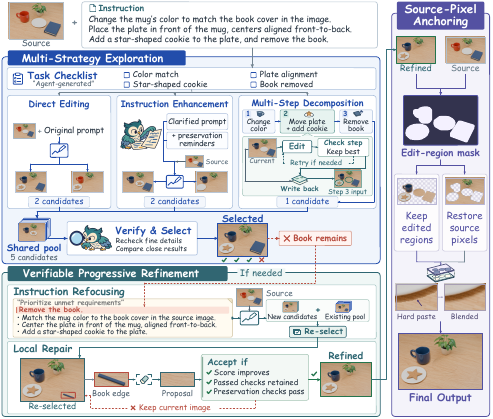}
  \caption{
  Overview of C\textsuperscript{3}-Edit Agent: Multi-Strategy Exploration, Verifiable Progressive Refinement, and Source-Pixel Anchoring.
  }
  \label{fig:c3edit_agent}
\end{figure}

\subsection{Evaluation Protocol}

Our protocol (Fig.~\ref{fig:c3edit_main}) evaluates complex image editing along two key dimensions: instruction following and visual consistency. The latter is further decomposed into target attribute preservation and non-target consistency, with their respective evaluation regions defined as $R_{\mathrm{TAP}}$ and $R_{\mathrm{NTC}}$. 

\noindent\textbf{Instruction Following.}
Instead of subjective holistic scoring, we evaluate execution via an atomic, verifiable checklist. Each atomic operation is paired with a binary check question expecting a strict ``Yes'' upon completion. Using Gemini 3.1 Pro as the judge given $I_{\mathrm{src}}$, $I_{\mathrm{edit}}$, the instruction, and the checklist, we report two metrics: (1) Instruction Satisfaction Rate (ISR), the average ratio of satisfied atomic operations per instruction, and (2) Strict Instruction Accuracy (SIA), the percentage of instructions with all operations completed.

\noindent\textbf{Target Attribute Preservation.}
This dimension evaluates whether edited targets preserve visual attributes not instructed to change; for instance, changing a person's pose should preserve their facial appearance, clothing, and hairstyle. To accommodate the spatial flexibility of image editing, we restrict evaluation to the region $R_{\mathrm{TAP}}$ jointly derived from $I_{\mathrm{src}}$ and $I_{\mathrm{edit}}$. Conditioned on the instruction, Gemini 3.8 Flash~\cite{google_deepmind_gemini_38_flash_2026} grounds the target objects in $I_{\mathrm{src}}$ and the legitimately affected outcomes (rather than arbitrary visual changes) in $I_{\mathrm{edit}}$ to predict bounding boxes. SAM2~\cite{ravi2025sam} converts these into binary masks $M_{\mathrm{src}}$ and $M_{\mathrm{edit}}$, whose union forms $R_{\mathrm{TAP}} = M_{\mathrm{src}} \cup M_{\mathrm{edit}}$. Because this assessment requires semantic reasoning rather than pixel-level similarity, we employ Gemini 3.1 Pro as the judge. Given the instruction and both images with $R_{\mathrm{TAP}}$ highlighted, it identifies significant and minor discrepancies and assigns a 1--5 score according to a carefully crafted rubric.

\noindent\textbf{Non-Target Consistency.}
This dimension evaluates whether regions outside the editing targets remain strictly preserved relative to the source image; for instance, recoloring a vehicle must leave surrounding pedestrians, architecture, and reflections identical. Accordingly, we define the non-target region as the spatial complement of the target area, given by $R_{\mathrm{NTC}} = \overline{R_{\mathrm{TAP}}}$. Over $R_{\mathrm{NTC}}$, we compute PSNR and SSIM between $I_{\mathrm{src}}$ and $I_{\mathrm{edit}}$ to measure pixel-level and structural consistency, respectively. Unlike target attribute preservation, which relies on semantic reasoning, non-target consistency demands strict pixel-level invariance; deterministic metrics capture this far more reliably than MLLMs without overlooking subtle deviations. For global edits (e.g., style or tone changes) where $R_{\mathrm{TAP}}$ spans the entire image (so $R_{\mathrm{NTC}} = \emptyset$), visual consistency is scored directly by the MLLM judge without evaluating non-target consistency.

\section{\texorpdfstring{C\textsuperscript{3}-Edit Agent}{C3-Edit Agent}}
\label{sec:method_agent}

Given a source image $I_{\mathrm{src}}$ and a complex instruction, C\textsuperscript{3}-Edit Agent (Fig.~\ref{fig:c3edit_agent}) operates in three sequential stages: (1)~\emph{Multi-Strategy Exploration} to generate and rank candidates across diverse paths; (2)~\emph{Verifiable Progressive Refinement} to rectify residual errors from global adjustments to local repairs; and (3)~\emph{Source-Pixel Anchoring} to eliminate visual drift by restoring unedited source regions.

\subsection{Multi-Strategy Exploration}

Complex editing varies in operation coupling: some tasks require holistic harmony, while others hinge on strict localized constraints. Since no single paradigm fits all complexity regimes, C\textsuperscript{3}-Edit Agent extracts an atomic binary checklist and explores three orthogonal strategies in parallel.

\noindent\textbf{Parallel Generation.}
Rather than relying on a single trajectory, C\textsuperscript{3}-Edit Agent generates candidates through three complementary pathways tailored to distinct failure modes:
(1)~\emph{Direct Editing} performs end-to-end execution on $I_{\mathrm{src}}$ with varying random seeds; it excels at retaining overall scene coherence without sequential drift, yet often misses isolated details under high task density.
(2)~\emph{Instruction Enhancement} grounds the prompt in visual evidence extracted from $I_{\mathrm{src}}$ alongside explicit preservation cues; this mitigates linguistic ambiguity and protects invariant attributes, but occasionally introduces semantic shifts through prompt reformulation.
(3)~\emph{Multi-Step Decomposition} schedules coupled requirements into a dependency-ordered pipeline, executing and verifying each sub-edit sequentially; while effective at decoupling complex instructions, iterative passes risk semantic accumulation and compositional drift.

\noindent\textbf{Candidate Ranking.}
All candidates are scored against the full checklist. When top contenders yield comparable scores, the agent re-evaluates strict fine-grained constraints (e.g., entity counts, and spatial relations) and resolves ties via direct pairwise visual comparison. The winning candidate $I_{\mathrm{base}}$ and its residual failed checks then proceed to refinement.

\subsection{Verifiable Progressive Refinement}

To address remaining failures in $I_{\mathrm{base}}$, we perform coarse-to-fine refinement driven by verification feedback.

\noindent\textbf{Global Instruction Refocusing.}
Guided by unmet checks, C\textsuperscript{3}-Edit Agent prioritizes residual requirements within the complete instruction while retaining satisfied ones. The editor then re-executes editing from $I_{\mathrm{src}}$ to generate refocused candidates. These candidates enter the pool for re-selection, allowing the model to jointly re-coordinate coupled edits under the original scene context.

\noindent\textbf{Monotonic Local Repair.}
If minor discrepancies persist, C\textsuperscript{3}-Edit Agent isolates them for local inpainting. A repair proposal is accepted if and only if it strictly improves the checklist score without violating previously satisfied checks or altering key preserved regions.

\subsection{Source-Pixel Anchoring}

Generative editing often causes unintended drift in non-target regions even when instructions are satisfied. To enforce strict background consistency, we anchor non-edited regions back to the original source. 
The agent derives a unified editing mask $M$ by taking the union of the localized modification regions detected in both $I_{\mathrm{src}}$ and the refined image. For local editing tasks, the final output is synthesized as:
\begin{equation}
    I_{\mathrm{final}} = \mathcal{B}\big(I_{\mathrm{refined}} \odot M + I_{\mathrm{src}} \odot (1 - M)\big),
\end{equation}
where $\odot$ denotes element-wise multiplication, and $\mathcal{B}(\cdot)$ applies edge blending along the mask boundary to ensure seamless transitions. For global editing tasks, this anchoring step is unnecessary, as the edits affect the entire image.

%% file: sections/4_experiment.tex
\section{Experiments}
\label{sec:experiment}

\subsection{Settings}

\noindent\textbf{Comparison Methods.} 
We systematically evaluate 21 representative image editing approaches across three categories: \textbf{7 closed-source models}, including Nano Banana Pro~\cite{googleNanoBanana}, Nano Banana 2~\cite{googleNanoBanana}, GPT Image 2~\cite{openaiGPTImage}, GPT Image 1.5~\cite{openaiGPTImage}, Qwen-Image-3.0~\cite{qwen2026image3}, HunyuanImage-3.5~\cite{tencentHyImage35}, and Seedream 5.0 Lite~\cite{bytedanceSeedream5}; \textbf{10 open-source models}, including Qwen-Image-2.1~\cite{qwen2026image21}, Qwen-Image-Edit-2511~\cite{wu2025qwen}, HunyuanImage-3.0~\cite{cao2025hunyuanimage}, JoyAI-Image-Edit~\cite{song2026joyai}, FireRed-Image-Edit-1.0~\cite{firered2026rededit}, FLUX.2 [dev]~\cite{blackForestLabsFlux2}, Boogu-Image-0.1-Edit~\cite{chen2026boogu}, Step1X-Edit~\cite{liu2025step1x}, LongCat-Image-Edit~\cite{LongCat-Image}, and SenseNova-U1~\cite{sensenova2026sensenovau1}; and \textbf{4 agentic methods}: IMAGAgent~\cite{shen2026imagagent}, EditThinker~\cite{li2025editthinker}, RISE-Agent~\cite{yang2026reasoning}, and our proposed C\textsuperscript{3}-Edit Agent.

\noindent\textbf{C\textsuperscript{3}-Edit Agent Configuration.}
We employ Gemini 3.8 Flash for planning, verification, and localization; Qwen-Image-2.1-Turbo for image editing; and SAM2 for segmentation. During execution, each task is budgeted with one prompt refocusing round, up to two local repair attempts, and a three-step decomposition with two global retries.

\input{tables/main_if}

\subsection{\texorpdfstring{Main Results on C\textsuperscript{3}-Edit Bench}{Main Results on C3-Edit Bench}}

\noindent\textbf{Instruction Following.}
Tab.~\ref{tab:instruction-following} reveals that current models remain unreliable at completing complex instructions, even when most individual edits are satisfied. While GPT Image 2 leads across all difficulty levels, our C\textsuperscript{3}-Edit Agent achieves the highest overall ISR and SIA among agentic methods, with performance comparable to leading closed-source models such as Nano Banana 2 and Nano Banana Pro. However, GPT Image 2's 87.28\% ISR on Extreme translates into only 41.38\% SIA, meaning over half the tasks fail to satisfy all requested operations. From Easy to Extreme, its ISR decreases by just 5.25 points, whereas SIA drops by 43.32 points. Qwen-Image-2.1 exhibits an even more striking discrepancy: ISR increases from 67.58\% to 72.70\%, while SIA falls from 47.54\% to 8.42\%. These results expose a limitation easily obscured by average satisfaction scores: models can fulfill much of an instruction without reliably delivering a fully correct result. Open-source models face an especially large shortfall, with even the strongest, HunyuanImage-3.0, completing only 11.23\% of Extreme tasks. Reliable satisfaction of all requested operations remains an open challenge.

\noindent\textbf{Visual Consistency.}
Tab.~\ref{tab:visual-consistency} highlights unintended changes as a persistent weakness of current editors. Despite leading in instruction following, GPT Image 2 exhibits a marked decline in both target attribute preservation and non-target consistency from Easy to Extreme: TAP drops from 4.18 to 2.80, and non-target SSIM from 0.8608 to 0.4531. Thus, its ability to execute complex instructions is accompanied by limited control over content that should remain unchanged. Preservation also varies across regions: HunyuanImage-3.5 achieves the highest overall TAP, while Nano Banana Pro leads in non-target consistency, suggesting that protecting target attributes and surrounding content requires distinct capabilities. Our C\textsuperscript{3}-Edit Agent achieves the best NTC performance, reaching 31.50 PSNR and 0.9046 SSIM. Conversely, preservation scores alone can obscure editing failures. Step1X-Edit approaches HunyuanImage-3.0 in overall TAP (3.11 vs.\ 3.17), despite substantially lower SIA (4.38\% vs.\ 36.08\%). This discrepancy suggests that high preservation scores may partly reflect incomplete editing rather than genuinely controlled preservation. Reliable editing therefore requires finer control over the extent and location of changes.

\input{tables/main_vc}

\subsection{Analysis Across Complexity Dimensions}

To disentangle the effect of each complexity dimension, we conduct a strictly controlled analysis in Fig.~\ref{fig:across_dim} over aligned sample subsets, varying one dimension at a time while constraining the remaining two to fixed ranges. Further details on the analysis setup are provided in the Appendix. Increasing complexity along any single dimension degrades performance, confirming that scene, constraint, and compositional complexity each make an independent contribution to overall difficulty through distinct degradation patterns. Specifically, higher scene complexity ($\text{L1}\rightarrow\text{L4}$) reduces SIA and induces steep drops in TAP and PSNR as visual clutter amplifies target interference and background drift. By contrast, adding constraints causes a sharp decline in SIA (most notably from 1--2 to 3--4) while leaving PSNR largely stable, indicating that constraints primarily bottleneck execution precision rather than background preservation. Finally, scaling operation count steadily impairs all three metrics due to compounding errors and cumulative editing drift.

\begingroup
\setlength{\intextsep}{2pt}
\begin{figure}[H]
    \centering
    \includegraphics[width=.96\linewidth]{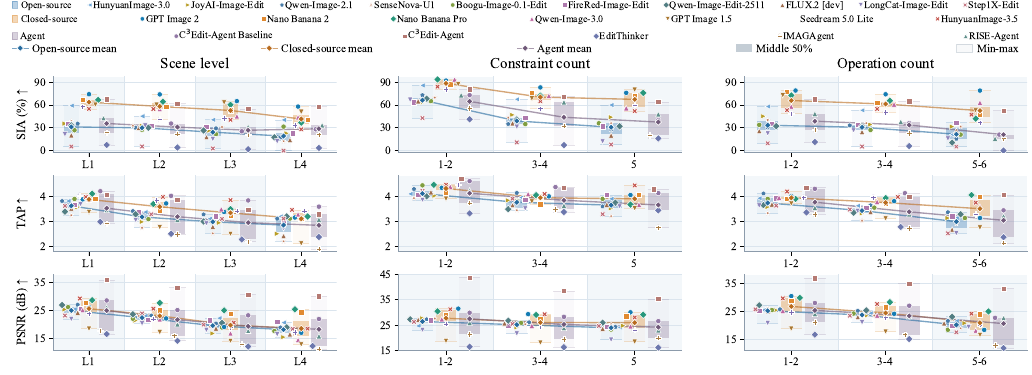}
    \caption{Controlled analysis of model performance across three complexity dimensions: scene level (left), constraint count (middle), and operation count (right). Rows show SIA, TAP, and PSNR (top to bottom); boxes mark per-category middle 50\% and min--max ranges.}
    \label{fig:across_dim}
    
\end{figure}
\endgroup

\subsection{Validity of MLLM-as-a-Judge}

We evaluate the alignment between MLLM judges and human judgments on 100 image-editing cases, approximately evenly distributed across four difficulty levels. Five representative image editing models (FLUX.2-klein-9B, GPT Image 1, Nano Banana, Qwen-Image-2.1, and Qwen-Image-Edit-2511) contribute 500 samples. Two human experts provide binary checklist annotations for each atomic checklist question in Instruction Following (IF) and 1--5 ratings for Target Attribute Preservation (TAP).
Since both ISR and SIA are computed from these binary judgments, evaluating question-level alignment directly validates the basis of both metrics.
We measure alignment using Accuracy and F1 for IF, and Spearman correlation and MAE for TAP. As shown in Tab.~\ref{tab:judge_alignment}, Gemini 3.1 Pro achieves the best performance among MLLM judges on three of the four metrics, with Gemini 3.8 Flash achieving a slightly lower MAE on TAP. The Human row reports the agreement between the two experts, serving as a practical upper bound. Overall, Gemini 3.1 Pro demonstrates the strongest alignment with human judgments, and is therefore selected as our judge for subsequent evaluations.

\input{tables/human_align}

\subsection{\texorpdfstring{Ablation Study of C\textsuperscript{3}-Edit Agent}{Ablation Study of C3-Edit Agent}}

As shown in Tab.~\ref{tab:agent_ablation}, with all components disabled, Qwen-Image-2.1-Turbo serves as the baseline (ISR/SIA: 69.48\%/22.38\%; TAP: 3.73). MSE substantially boosts instruction following to 82.30\%/43.33\% through diverse candidate exploration and checklist-based selection. VPR further elevates ISR/SIA to 84.11\%/46.65\% by resolving residual failures, while SPA restores unedited regions, lifting PSNR/SSIM to 31.50/0.9046 and ISR/SIA to 84.39\%/47.34\%. Meanwhile, TAP stays nearly invariant (3.70--3.74): the minor drop to 3.70 stems from a natural trade-off, as editing previously missed targets (rather than leaving them untouched) and edge blending in SPA introduce slight variation, a minor cost far outweighed by the gains in editing accuracy and non-target consistency.

\input{tables/ablation}

%% file: tables/main_if.tex
\begin{table}[!htbp]
\centering
\fontsize{8.3}{10.0}\selectfont
\setlength{\tabcolsep}{2.0pt}
\renewcommand{\arraystretch}{1.09}
\caption{Instruction-following evaluation. Results are reported in Instruction Satisfaction Rate (ISR, \%) and Strict Instruction Accuracy (SIA, \%). The top-three scores within each group are bolded and highlighted in \first{red}, \second{blue}, and \third{green}, respectively.}
\label{tab:instruction-following}
\begin{tabular*}{\textwidth}{@{\extracolsep{\fill}}cl cccccccc cc@{}}
\toprule
\multirow{2}{*}{\textbf{Category}} & \multirow{2}{*}{\textbf{Model}}
& \multicolumn{2}{c}{\textbf{Easy}}
& \multicolumn{2}{c}{\textbf{Medium}}
& \multicolumn{2}{c}{\textbf{Hard}}
& \multicolumn{2}{c}{\textbf{Extreme}}
& \multicolumn{2}{c}{\textbf{Overall}} \\
\cmidrule(lr){3-4} \cmidrule(lr){5-6} \cmidrule(lr){7-8} \cmidrule(lr){9-10} \cmidrule(lr){11-12}
& & ISR$\uparrow$ & SIA$\uparrow$
  & ISR$\uparrow$ & SIA$\uparrow$
  & ISR$\uparrow$ & SIA$\uparrow$
  & ISR$\uparrow$ & SIA$\uparrow$
  & ISR$\uparrow$ & SIA$\uparrow$ \\
\midrule

\multirow{7}{*}{\rotatebox[origin=c]{90}{\textbf{Closed-source}}}
& GPT Image 2~\cite{openaiGPTImage}
& \first{92.53} & \first{84.70}
& \first{90.58} & \first{70.11}
& \first{87.80} & \first{54.45}
& \first{87.28} & \first{41.38}
& \first{89.35} & \first{61.61} \\

& Nano Banana 2~\cite{googleNanoBanana}
& 87.07 & \third{78.14}
& 85.91 & 53.57
& \second{83.32} & \second{39.32}
& \second{81.50} & \second{26.32}
& \second{84.34} & \third{46.85} \\

& Nano Banana Pro~\cite{googleNanoBanana}
& \third{88.62} & \third{78.14}
& \second{86.99} & \third{57.24}
& \third{81.38} & \third{38.80}
& \third{81.06} & \third{24.39}
& \third{84.26} & \second{47.51} \\

& Qwen-Image-3.0~\cite{qwen2026image3}
& \second{89.53} & \second{79.23}
& 83.63 & 51.12
& 80.30 & 35.94
& 80.74 & 21.05
& 82.84 & 45.03 \\

& GPT Image 1.5~\cite{openaiGPTImage}
& 86.34 & 75.41
& \third{86.72} & \second{59.51}
& 79.38 & 35.77
& 73.82 & 15.14
& 81.67 & 45.03 \\

& Seedream 5.0 Lite~\cite{bytedanceSeedream5}
& 81.60 & 66.67
& 80.29 & 43.15
& 75.24 & 22.92
& 72.24 & 11.93
& 77.21 & 33.62 \\

& HunyuanImage-3.5~\cite{tencentHyImage35}
& 82.70 & 68.85
& 80.56 & 44.87
& 74.53 & 21.09
& 69.76 & 7.72
& 76.71 & 33.08 \\

\midrule

\multirow{10}{*}{\rotatebox[origin=c]{90}{\textbf{Open-source}}}
& HunyuanImage-3.0~\cite{cao2025hunyuanimage}
& \first{84.61} & \first{73.77}
& \first{80.07} & \first{42.19}
& \first{78.50} & \first{29.43}
& \first{73.56} & \first{11.23}
& \first{78.82} & \first{36.08} \\

& JoyAI-Image-Edit~\cite{song2026joyai}
& \third{68.21} & \third{49.73}
& \second{72.73} & \third{29.91}
& \second{69.81} & \third{17.71}
& 68.97 & 6.67
& \second{70.41} & \second{24.00} \\

& Qwen-Image-2.1~\cite{qwen2026image21}
& 67.58 & 47.54
& 70.32 & 27.68
& \third{69.25} & 15.36
& \second{72.70} & \third{8.42}
& \third{70.14} & 22.62 \\

& SenseNova-U1~\cite{sensenova2026sensenovau1}
& \second{68.94} & \second{51.91}
& \third{71.85} & \second{30.13}
& 66.92 & 13.02
& 67.16 & 5.61
& 68.96 & \third{22.77} \\

& Boogu-Image-0.1-Edit~\cite{chen2026boogu}
& 63.93 & 44.81
& 68.37 & 23.88
& 69.07 & \second{18.49}
& \third{70.66} & \second{10.53}
& 68.45 & 22.31 \\

& FireRed-Image-Edit-1.0~\cite{firered2026rededit}
& 65.66 & 46.99
& 69.74 & 27.68
& 67.15 & 15.36
& 67.15 & 7.37
& 67.83 & 22.31 \\

& Qwen-Image-Edit-2511~\cite{wu2025qwen}
& 67.85 & 48.09
& 68.66 & 23.88
& 65.76 & 12.24
& 65.33 & 6.32
& 66.96 & 20.00 \\

& FLUX.2 [dev]~\cite{blackForestLabsFlux2}
& 63.66 & 42.08
& 63.65 & 19.42
& 60.83 & 8.59
& 63.18 & 3.16
& 62.72 & 15.85 \\

& LongCat-Image-Edit~\cite{LongCat-Image}
& 62.11 & 40.98
& 62.65 & 17.19
& 61.17 & 8.07
& 59.95 & 2.11
& 61.54 & 14.54 \\

& Step1X-Edit~\cite{liu2025step1x}
& 43.35 & 21.31
& 39.35 & 3.57
& 33.28 & 0.52
& 30.27 & 0.00
& 36.13 & 4.38 \\

\midrule

\multirow{4}{*}{\rotatebox[origin=c]{90}{\textbf{Agentic}}}
& C\textsuperscript{3}-Edit Agent (Ours)
& \first{84.52} & \first{72.68}
& \first{86.35} & \first{57.05}
& \first{83.99} & \first{41.25}
& \first{81.74} & \first{23.94}
& \first{84.39} & \first{47.34} \\

& RISE-Agent~\cite{yang2026reasoning}
& \second{77.87} & \second{65.57}
& \second{74.00} & \second{30.80}
& \second{69.60} & \second{15.89}
& \second{64.34} & \second{3.51}
& \second{71.13} & \second{25.31} \\

& IMAGAgent~\cite{shen2026imagagent}
& \third{61.02} & \third{39.89}
& \third{62.42} & \third{18.39}
& \third{60.83} & \third{8.36}
& \third{48.03} & \third{0.00}
& \third{58.59} & \third{14.42} \\

& EditThinker~\cite{li2025editthinker}
& 40.98 & 20.22
& 39.98 & 3.57
& 32.90 & 0.52
& 30.75 & \third{0.00}
& 36.01 & 4.23 \\

\bottomrule
\end{tabular*}

\end{table}

%% file: tables/main_vc.tex
\begin{table}[tp]
\centering
\small
\setlength{\tabcolsep}{1.25pt}
\renewcommand{\arraystretch}{1.04}
\caption{Visual consistency evaluation. Results are reported in Target Attribute Preservation (TAP) and Non-Target Consistency (NTC, measured by PSNR and SSIM). The top-three scores within each group are bolded and highlighted in \first{red}, \second{blue}, and \third{green}, respectively.}
\label{tab:visual-consistency}
\resizebox{\linewidth}{!}{%
\begin{tabular}{@{}cl *{15}{c}@{}}
\toprule
\multirow{3}{*}{\textbf{Category}} & \multirow{3}{*}{\textbf{Model}}
& \multicolumn{3}{c}{\textbf{Easy}}
& \multicolumn{3}{c}{\textbf{Medium}}
& \multicolumn{3}{c}{\textbf{Hard}}
& \multicolumn{3}{c}{\textbf{Extreme}}
& \multicolumn{3}{c}{\textbf{Overall}} \\
\cmidrule(lr){3-5} \cmidrule(lr){6-8} \cmidrule(lr){9-11} \cmidrule(lr){12-14} \cmidrule(lr){15-17}
& & \multirow{2}{*}{TAP$\uparrow$} & \multicolumn{2}{c}{NTC}
    & \multirow{2}{*}{TAP$\uparrow$} & \multicolumn{2}{c}{NTC}
    & \multirow{2}{*}{TAP$\uparrow$} & \multicolumn{2}{c}{NTC}
    & \multirow{2}{*}{TAP$\uparrow$} & \multicolumn{2}{c}{NTC}
    & \multirow{2}{*}{TAP$\uparrow$} & \multicolumn{2}{c}{NTC} \\
\cmidrule(lr){4-5} \cmidrule(lr){7-8} \cmidrule(lr){10-11} \cmidrule(lr){13-14} \cmidrule(lr){16-17}
& & & PSNR$\uparrow$ & SSIM$\uparrow$
    & & PSNR$\uparrow$ & SSIM$\uparrow$
    & & PSNR$\uparrow$ & SSIM$\uparrow$
    & & PSNR$\uparrow$ & SSIM$\uparrow$
    & & PSNR$\uparrow$ & SSIM$\uparrow$ \\
\midrule

\multirow{7}{*}{\rotatebox[origin=c]{90}{\textbf{Closed-source}}}

& GPT Image 2~\cite{openaiGPTImage}
& \second{4.18} & \third{29.40} & \first{0.8608}
& 3.47 & 21.53 & 0.6885
& 3.05 & 16.84 & 0.5085
& 2.80 & 15.59 & 0.4531
& 3.26 & 20.05 & 0.6129 \\

& Nano Banana 2~\cite{googleNanoBanana}
& 3.96 & 28.70 & 0.8332
& 3.51 & \second{24.99} & \second{0.7866}
& 3.16 & \second{23.64} & \second{0.8000}
& 3.02 & \second{22.74} & \second{0.7970}
& 3.36 & \second{24.82} & \second{0.8006} \\

& Nano Banana Pro~\cite{googleNanoBanana}
& 4.09 & \second{29.95} & \third{0.8460}
& \second{3.73} & \first{26.12} & \first{0.7996}
& \second{3.33} & \first{24.90} & \first{0.8077}
& \second{3.33} & \first{24.47} & \first{0.8189}
& \second{3.58} & \first{26.11} & \first{0.8133} \\

& Qwen-Image-3.0~\cite{qwen2026image3}
& 4.12 & 25.96 & 0.7685
& \third{3.65} & 20.31 & 0.6000
& \third{3.32} & 15.31 & 0.3809
& \third{3.22} & 14.07 & 0.3393
& \third{3.52} & 18.66 & 0.5162 \\

& GPT Image 1.5~\cite{openaiGPTImage}
& 3.68 & 18.66 & 0.6156
& 2.90 & 15.87 & 0.4606
& 2.30 & 12.72 & 0.2903
& 1.95 & 11.78 & 0.2560
& 2.62 & 14.67 & 0.3993 \\

& Seedream 5.0 Lite~\cite{bytedanceSeedream5}
& \third{4.15} & 24.89 & 0.7568
& 3.64 & 20.97 & 0.6378
& 3.30 & 17.54 & 0.5066
& 3.02 & 16.63 & 0.4720
& 3.48 & 19.84 & 0.5893 \\

& HunyuanImage-3.5~\cite{tencentHyImage35}
& \first{4.21} & \first{30.26} & \second{0.8567}
& \first{3.89} & \third{24.34} & \third{0.7227}
& \first{3.73} & \third{19.17} & \third{0.5597}
& \first{3.72} & \third{18.47} & \third{0.5375}
& \first{3.85} & \third{22.76} & \third{0.6639} \\

\midrule

\multirow{10}{*}{\rotatebox[origin=c]{90}{\textbf{Open-source}}}

& HunyuanImage-3.0~\cite{cao2025hunyuanimage}
& \third{3.89} & 25.31 & 0.7940
& \second{3.40} & \first{22.92} & \first{0.7217}
& 2.89 & \second{20.59} & \second{0.6698}
& \third{2.72} & \first{20.57} & \second{0.6916}
& \second{3.17} & \first{22.19} & \first{0.7125} \\

& JoyAI-Image-Edit~\cite{song2026joyai}
& 3.73 & 26.11 & \third{0.7953}
& 3.03 & 20.26 & 0.6367
& 2.78 & 15.88 & 0.4551
& 2.52 & 14.86 & 0.4192
& 2.94 & 18.99 & 0.5705 \\

& Qwen-Image-2.1~\cite{qwen2026image21}
& \second{3.94} & \second{26.94} & 0.7583
& \first{3.43} & \third{22.59} & 0.6639
& \first{3.13} & \third{19.36} & 0.5873
& \first{2.92} & 18.51 & 0.5723
& \first{3.30} & \third{21.64} & 0.6407 \\

& SenseNova-U1~\cite{sensenova2026sensenovau1}
& 3.43 & \third{26.23} & 0.7833
& 2.75 & 21.20 & 0.6426
& 2.26 & 17.72 & 0.5047
& 2.08 & 16.43 & 0.4558
& 2.55 & 20.17 & 0.5922 \\

& Boogu-Image-0.1-Edit~\cite{chen2026boogu}
& \first{3.98} & 26.05 & 0.7866
& 3.18 & 21.31 & 0.6947
& 2.75 & 18.06 & \third{0.5889}
& 2.48 & 15.97 & 0.5361
& 3.01 & 20.21 & 0.6506 \\

& FireRed-Image-Edit-1.0~\cite{firered2026rededit}
& 3.85 & 25.91 & 0.7742
& \third{3.31} & 22.14 & \third{0.6977}
& \third{2.90} & \first{20.84} & \first{0.6953}
& \third{2.72} & \second{20.45} & \first{0.7045}
& \third{3.13} & \second{22.09} & \second{0.7111} \\

& Qwen-Image-Edit-2511~\cite{wu2025qwen}
& 3.75 & \first{27.29} & \first{0.8222}
& 3.18 & \first{22.92} & \second{0.7100}
& 2.74 & 19.22 & 0.5795
& 2.69 & 17.68 & 0.5138
& 3.02 & 21.62 & \third{0.6553} \\

& FLUX.2 [dev]~\cite{blackForestLabsFlux2}
& 3.84 & 26.12 & \second{0.8174}
& 3.02 & 20.87 & 0.6590
& 2.47 & 16.93 & 0.5126
& 2.00 & 14.65 & 0.4332
& 2.75 & 19.50 & 0.6025 \\

& LongCat-Image-Edit~\cite{LongCat-Image}
& 3.70 & 22.15 & 0.7556
& 3.11 & 19.32 & 0.6254
& 2.78 & 16.75 & 0.4858
& 2.58 & 15.72 & 0.4448
& 2.98 & 18.40 & 0.5735 \\

& Step1X-Edit~\cite{liu2025step1x}
& 3.81 & 25.53 & 0.7728
& 3.19 & 21.51 & 0.6667
& \second{2.96} & 19.21 & 0.5871
& \second{2.75} & \third{18.87} & \third{0.5812}
& 3.11 & 21.02 & 0.6454 \\

\midrule

\multirow{4}{*}{\rotatebox[origin=c]{90}{\textbf{Agentic}}}
& C\textsuperscript{3}-Edit Agent (Ours)
& \first{4.38} & \first{40.93} & \first{0.9713}
& \first{3.82} & \first{32.49} & \first{0.9220}
& \first{3.49} & \first{28.19} & \first{0.8795}
& \first{3.37} & \first{25.27} & \first{0.8393}
& \first{3.70} & \first{31.50} & \first{0.9046} \\

& RISE-Agent~\cite{yang2026reasoning}
& \second{3.87} & \second{25.24} & \second{0.7919}
& \second{3.25} & \second{20.48} & \second{0.6281}
& \second{2.78} & \second{16.02} & \second{0.4305}
& \second{2.50} & \second{14.79} & \second{0.3762}
& \second{3.04} & \second{19.00} & \second{0.5547} \\

& IMAGAgent~\cite{shen2026imagagent}
& \third{3.13} & \third{20.30} & \third{0.6730}
& 2.38 & \third{14.79} & \third{0.4846}
& 1.89 & 11.87 & 0.3030
& 1.68 & 10.89 & 0.2567
& 2.19 & \third{14.21} & \third{0.4240} \\

& EditThinker~\cite{li2025editthinker}
& 3.00 & 16.83 & 0.5792
& \third{2.48} & 13.49 & 0.4078
& \third{2.29} & \third{12.38} & \third{0.3116}
& \third{2.03} & \third{11.73} & \third{0.2879}
& \third{2.40} & 13.43 & 0.3876 \\

\bottomrule
\end{tabular}%
}
\end{table}

%% file: tables/human_align.tex
\begin{table}[!htbp]
    \centering
    \caption{
        Alignment between MLLM and human judgments on instruction following (IF) and target attribute preservation (TAP). \textbf{Bold} and \underline{underlined} indicate the best and second-best results, respectively. The last row reports agreement among human experts.
    }
    \label{tab:judge_alignment}
    \small
    \setlength{\tabcolsep}{4pt}
    \renewcommand{\arraystretch}{1.0}
    \begin{tabular*}{.78\linewidth}{
        @{\extracolsep{\fill}}lcccc@{}
    }
        \toprule
        \multirow{2}{*}{\textbf{Judge Model}}
        & \multicolumn{2}{c}{\textbf{IF}}
        & \multicolumn{2}{c}{\textbf{TAP}} \\
        \cmidrule(lr){2-3}
        \cmidrule(lr){4-5}
        & \textbf{Accuracy} $\uparrow$
        & \textbf{F1} $\uparrow$
        & \textbf{Spearman} $\uparrow$
        & \textbf{MAE} $\downarrow$ \\
        \midrule
        Qwen3.8-27B
        & 0.8206
        & 0.8643
        & 0.1458
        & 1.240 \\

        GPT-5.6 Terra
        & 0.8313
        & 0.8747
        & 0.5185
        & 0.844 \\

        Gemini 3.8 Flash
        & \underline{0.8487}
        & \underline{0.8812}
        & \underline{0.5867}
        & \textbf{0.800} \\

        Gemini 3.1 Pro
        & \textbf{0.8532}
        & \textbf{0.8866}
        & \textbf{0.6216}
        & \underline{0.832} \\
        \midrule
        Human
        & 0.8768
        & 0.9059
        & 0.7242
        & 0.596 \\
        \bottomrule
    \end{tabular*}

\end{table}

%% file: tables/ablation.tex
\begin{table}[!htbp]
    \centering
    \caption{Ablation study of C\textsuperscript{3}-Edit Agent on Multi-Strategy Exploration (MSE), Verifiable Progressive Refinement (VPR), and Source-Pixel Anchoring (SPA). \textbf{Bold} and \underline{underlined} indicate the best and second-best results, respectively.}
    \label{tab:agent_ablation}
    \small
    \setlength{\tabcolsep}{2pt}
    \renewcommand{\arraystretch}{1.0}
    \begin{tabular*}{.88\linewidth}{@{\extracolsep{\fill}}cccccccc@{}}
        \toprule
        \multicolumn{3}{c}{\textbf{Modules}} &
        \multicolumn{2}{c}{\textbf{IF}} &
        \multicolumn{3}{c}{\textbf{VC}} \\
        \cmidrule(lr){1-3} \cmidrule(lr){4-5} \cmidrule(lr){6-8}
        MSE & VPR & SPA &
        ISR$\uparrow$ & SIA$\uparrow$ &
        TAP$\uparrow$ & PSNR$\uparrow$ & SSIM$\uparrow$ \\
        \midrule
        \xmark & \xmark & \xmark &
        69.48 & 22.38 &
        \underline{3.73} & 24.26 & 0.7660 \\
        \cmark & \xmark & \xmark &
        82.30 & 43.33 &
        \textbf{3.74} & \underline{25.51} & \underline{0.7882} \\
        \cmark & \cmark & \xmark &
        \underline{84.11} & \underline{46.65} &
        3.71 & 25.38 & 0.7873 \\
        \cmark & \cmark & \cmark &
        \textbf{84.39} & \textbf{47.34} &
        3.70 & \textbf{31.50} & \textbf{0.9046} \\
        \bottomrule
    \end{tabular*}

\end{table}

%% file: sections/5_conclusion.tex
\section{Conclusion}
\label{sec:conclusion}

In this work, we present \textbf{C\textsuperscript{3}-Edit Bench}, a dedicated benchmark grounded in a systematic taxonomy of scene, constraint, and compositional complexity, paired with an evaluation protocol combining atomic checklist verification and region-decoupled visual consistency assessment. Extensive evaluations across 21 editing approaches  reveal a critical dilemma: while current models often satisfy isolated sub-goals, reliably completing compound instructions without inducing unintended content drift remains profoundly challenging—even the top-performing model, GPT Image 2, fully satisfies only 41.38\% of Extreme tasks. To mitigate these limitations, we introduce \textbf{C\textsuperscript{3}-Edit Agent}, a training-free framework integrating multi-strategy exploration, verifiable progressive refinement, and source-pixel anchoring, which achieves competitive strict instruction accuracy alongside the highest non-target consistency (31.50~dB PSNR, 0.9046~SSIM). We hope that our benchmark and agentic framework will foster future advances toward more controllable, fine-grained, and reliable complex image editing.

%% file: sections/appendix.tex
\section{Benchmark Construction Details}

\subsection{Source Image Curation}

\noindent\textbf{Image Sources and Sampling.}
Tab.~\ref{tab:supp_sources} breaks down our data sources from initial sampling to final tasks. To ensure broad visual diversity, we sampled 25,000 candidate images from seven real-world (82.0\%) and synthetic (18.0\%) datasets and applied the curation and verification pipeline in Sec.~\ref{sec:benchmark-construction}, ultimately yielding 1,300 benchmark tasks.

\input{tables/appendix/image_sources}

\noindent\textbf{Scene Complexity Stratification.}
We evaluated each candidate image at $512\times512$ resolution using IC9600~\cite{feng2022ic9600} to obtain a complexity score $s$. Guided by expert inspection of a sampled subset, we stratified the images into levels L1--L4 as follows:
\[
\mathrm{Level}(s) =
\begin{cases}
\mathrm{L1}, & \text{if } s \in [0.20, 0.32], \\
\mathrm{L2}, & \text{if } s \in [0.43, 0.46], \\
\mathrm{L3}, & \text{if } s \in [0.60, 0.65], \\
\mathrm{L4}, & \text{if } s \in [0.75, 1.00].
\end{cases}
\]
Samples outside these intervals were discarded. These thresholds align with human-perceived progression from simple to complex scenes, while the intervening gaps ensure clear visual separation between adjacent levels.

\noindent\textbf{Image Quality Filtering.}
We used Gemini 3 Flash~\cite{google2025gemini3flash} with the scoring prompt in Fig.~\ref{fig:prompt_filter} to assess visual quality and editability separately on a 1--5 scale. Enforcing stricter thresholds on lower-complexity levels, L1 images required a score of 5 on both criteria; L2 required at least 4 for visual quality and 5 for editability; and L3--L4 required at least 4 on both. From this filtered pool, we selected the source images for task generation.

\subsection{Editing Task Generation}

\noindent\textbf{Taxonomy of Atomic Operations.}
Tab.~\ref{tab:supp_ops} defines our 17 atomic operation types across four categories (\textit{Existence}, \textit{Attribute}, \textit{Spatial}, and \textit{Global}), providing an illustrative example for each. Each operation specifies a single, self-contained modification at the object, part, or global scene level.

\input{tables/appendix/atomic_operations}

\noindent\textbf{Taxonomy of Editing Constraints.}
Tab.~\ref{tab:supp_constraints} defines our five editing constraint types and provides an illustrative example for each. Rather than merely identifying the target, each constraint imposes a non-default requirement on the edit outcome, spanning appearance, spatial layout, count or scale, cross-object matching, and selective preservation.

\input{tables/appendix/editing_constraints}

\noindent\textbf{Instruction and Checklist Generation.}
Since more complex scenes offer richer editable content, we uniformly sampled a target operation count by complexity level: 1--5 for L1, 2--6 for L2, 3--7 for L3, and 4--8 for L4. Given the image and target count, we used Gemini 3.1 Pro~\cite{google2026gemini31pro} with the generation prompt in Fig.~\ref{fig:prompt_gen} to produce a structured JSON output. Specifically, the model analyzed the scene, planned constrained atomic edits paired with Yes/No verification questions (each expecting ``Yes'' upon successful execution), and synthesized all edits into a single, coherent English instruction. Finally, we enforced strict rule-based checks on the JSON format and operation counts.

\noindent\textbf{Task Difficulty Stratification.}
We computed the difficulty score ($\mathrm{DS}$) for each task using Eq.~\eqref{eq:difficulty-score} of the main paper. Based on manual review of sampled image-instruction pairs, we partitioned the benchmark into four tiers aligned with human judgment of editing difficulty:
\[
\mathrm{Tier}(\mathrm{DS}) =
\begin{cases}
\mathrm{Easy}, & \text{if } \mathrm{DS} < 6, \\
\mathrm{Medium}, & \text{if } 6 \le \mathrm{DS} < 15, \\
\mathrm{Hard}, & \text{if } 15 \le \mathrm{DS} < 23, \\
\mathrm{Extreme}, & \text{if } \mathrm{DS} \ge 23.
\end{cases}
\]

\subsection{Refinement and Verification}

\noindent\textbf{Automated Task Refinement.}
Using the refinement prompt in Fig.~\ref{fig:prompt_clean}, Gemini 3.1 Pro evaluated each candidate JSON task against its source image across three dimensions: \textit{Grounding and Executability}, \textit{Constraint Validity}, and \textit{Cross-Operation Consistency}. Based on this assessment, the model returned a \texttt{KEEP} or \texttt{REVISE} decision. When revision was needed, it conservatively repaired only flawed elements in the edit plan (atomic instructions, constraint labels, and verification questions) and updated the final instruction while leaving valid content unchanged.

\noindent\textbf{Expert Review.}
Human experts then examined every instruction and checklist alongside its source image through the review interface in Fig.~\ref{fig:expert-review}. They clarified ambiguous questions and removed tasks whose targets could not be reliably identified, yielding the final 1,300 benchmark tasks.

\section{Evaluation Protocol Details}

\subsection{Instruction Following}

\noindent\textbf{Judge Input and Prompt.}
Using the evaluation prompt in Fig.~\ref{fig:prompt_if}, Gemini 3.1 Pro evaluates each edited output in a single call given the source image, edited image, full instruction, and a numbered checklist. Each checklist item contains only its ID and verification question, and the judge outputs ``Yes'' only when all stated requirements are visibly satisfied. Compared with querying one question per call (Tab.~\ref{tab:supp_if_ablation}), this batched format reduced average total text input from 1,782.7 to 779.3 tokens per edited output while maintaining comparable human agreement (88.12\% vs.\ 88.31\%).

\input{tables/appendix/if_input_formats}

\noindent\textbf{Metric Computation.}
For an evaluation set of $N$ tasks, let $K_i$ denote the total number of atomic operations in task $i$, and let $c_i$ be the number of operations verified as satisfied ($c_i \le K_i$). The Instruction Satisfaction Rate ($\mathrm{ISR}$), measuring the average ratio of satisfied operations per instruction, is computed as:
\[
\mathrm{ISR} = \frac{100\%}{N} \sum_{i=1}^N \frac{c_i}{K_i}.
\]
The Strict Instruction Accuracy ($\mathrm{SIA}$), measuring the percentage of instructions with all operations completed, is defined as:
\[
\mathrm{SIA} = \frac{100\%}{N} \sum_{i=1}^N \mathbf{1}\{c_i = K_i\},
\]
where $\mathbf{1}\{\cdot\}$ denotes the indicator function.

\subsection{Visual Consistency}

\noindent\textbf{Mask Generation.}
Source masks are precomputed and human-verified during benchmark construction, whereas output masks are generated dynamically for each edited image. Specifically, Gemini 3.8 Flash~\cite{google_deepmind_gemini_38_flash_2026} locates edit targets using the grounding prompts in Figs.~\ref{fig:prompt_src_ground} and~\ref{fig:prompt_edit_ground} for the source and edited images, respectively. The predicted bounding boxes are then segmented at native resolution using SAM~2.1 Hiera Large~\cite{ravi2025sam} and merged into a composite mask; for global operations, the mask simply covers the entire image. We align each edited image and its mask to the source $H\times W$ grid via bicubic and nearest-neighbor interpolation, respectively. Finally, we take the union of the source and aligned output masks and dilate it with an elliptical kernel of radius $\mathrm{round}(0.02\min(H,W))$ pixels to obtain the target region $R_{\mathrm{TAP}}$, whose complement forms the non-target context $R_{\mathrm{NTC}}$.

\noindent\textbf{Judge Input and Prompt for TAP.}
Using the evaluation prompt in Fig.~\ref{fig:prompt_tap}, Gemini 3.1 Pro receives the full instruction alongside both images to score unintended changes within $R_{\mathrm{TAP}}$ on a 1--5 scale. To convey $R_{\mathrm{TAP}}$ to the judge, we compared three mask input strategies: (1) blacking out non-target regions with pure black, which eliminates visual context, hinders semantic understanding, and degrades judgment accuracy; (2) providing masks as separate images, which yields unreliable assessments as MLLMs struggle with multi-image comprehension beyond two images; and (3) our adopted approach of highlighting $R_{\mathrm{TAP}}$ directly on both images by dimming the exterior region (multiplying saturation by 0.3 and brightness by 0.4). This adopted format preserves full scene context while effectively focusing the judge within a standard two-image input.

\noindent\textbf{Metric Computation for NTC.}
We evaluate background preservation by computing PSNR and SSIM over the non-target context $R_{\mathrm{NTC}}$ on aligned 8-bit RGB images (data range $255$). Specifically, PSNR is calculated from the pixel-wise Mean Squared Error ($\mathrm{MSE}$) within $R_{\mathrm{NTC}}$, while SSIM is obtained by computing full-image per-channel maps with $7\times7$ uniform windows and averaging values over all window centers falling inside $R_{\mathrm{NTC}}$. Tasks with an empty $R_{\mathrm{NTC}}$ are excluded from both metrics, and near-identical regions ($\mathrm{MSE} \le 10^{-12}$, yielding infinite PSNR) are omitted when averaging PSNR.

\section{Additional Experimental Details}

\subsection{Human Alignment Evaluation}

To verify that our automated judge aligns with human judgment, we curated a representative subset of 100 tasks spanning all four difficulty tiers and collected outputs from five diverse editing models, yielding 500 edited images in total. Each output was evaluated independently by two human annotators. As detailed in Tab.~\ref{tab:humanalign_distributions}, this subset maintains balanced difficulty tiers (20.0\%--28.0\% per level) and covers the full range of human-judged ISR from complete failure to full success. For TAP, to prevent high-score bias and test the judge across the entire 1--5 rating scale, 50 outputs were deliberately replaced with degraded edits, ensuring that low-quality results (scores 1--2) comprise 20.1\% of ratings across the 500 evaluated images. To evaluate judge-human alignment on this set, we measure Accuracy and F1 score for binary checklist verification under IF, and Spearman's rank correlation ($\rho$) and Mean Absolute Error (MAE) for 1--5 quality ratings under TAP. The human annotation interfaces are shown in Fig.~\ref{fig:human_scoring}.

\input{tables/appendix/human_align_subset}

\subsection{Controlled Complexity Analysis}

Because scene clutter, constraint density, and operation count are inherently correlated, evaluating them in aggregate introduces confounding factors. To isolate the individual effect of each dimension in Fig.~\ref{fig:across_dim} of the main paper, we curated three aligned subsets following a strict controlled-variable design, systematically varying one target dimension while pinning the remaining two to fixed, narrow intervals. Let $L$, $C$, and $O$ denote scene level, constraint count, and operation count, respectively. 
For \textit{scene complexity}, we sweep $L \in \{\mathrm{L1}, \mathrm{L2}, \mathrm{L3}, \mathrm{L4}\}$ with $O \in [3, 4]$ and $C \in [4, 6]$ to maintain constant task scale. 
For \textit{constraint complexity}, we evaluate bins $C \in \{1\text{--}2, 3\text{--}4, 5\}$ while restricting scenes to $L \in \{\mathrm{L1}, \mathrm{L2}\}$ and operations to $O \in [1, 2]$. 
For \textit{compositional complexity}, we evaluate bins $O \in \{1\text{--}2, 3\text{--}4, 5\text{--}6\}$ with $L \in \{\mathrm{L1}, \mathrm{L2}\}$ and $C \in [4, 6]$. 
This design ensures that observed performance degradations stem purely from the targeted complexity dimension rather than cross-factor interference.

\begin{figure}[!htbp]
    \centering
    \includegraphics[width=.88\linewidth]{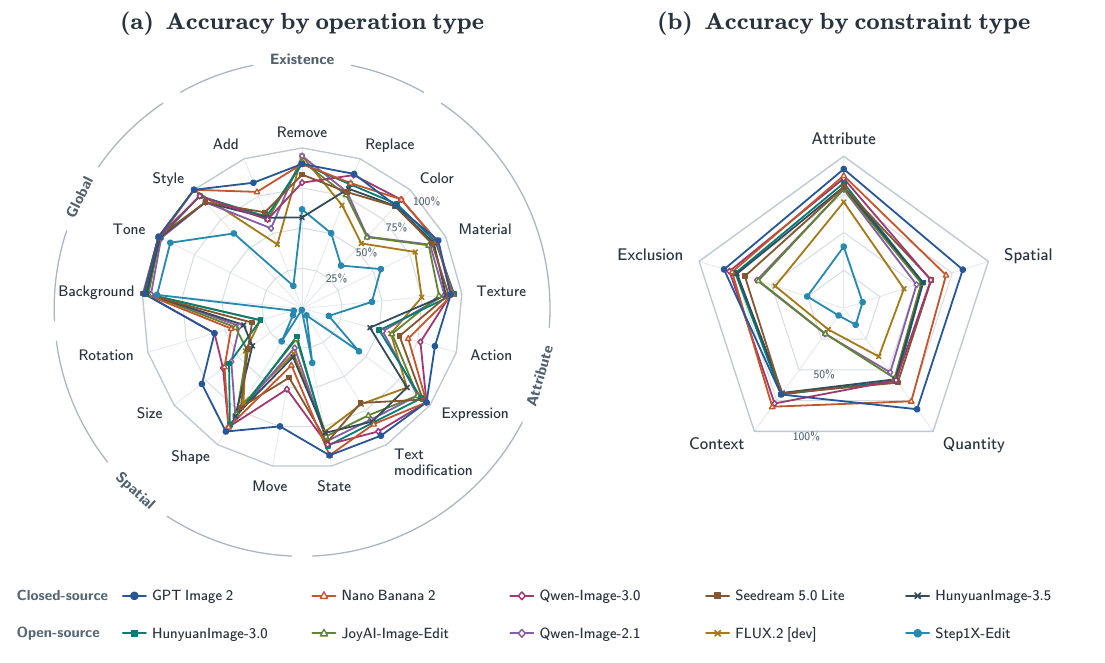}
    \caption{Atomic check accuracy (\%) by (a)~operation type and (b)~constraint type across ten representative models.}
    \label{fig:supp_type_accuracy}
\end{figure}

\section{Extended Results and Analysis}

\subsection{Performance by Operation Type}

Fig.~\ref{fig:supp_type_accuracy}(a) breaks down atomic check accuracy across the 17 operation types for ten representative models (five closed-source and five open-source). The results reveal a clear capability divide: while nearly all models achieve near-saturated accuracy on global modifications ($>$90\% on \textit{Background Change} and \textit{Tone Change}) and basic appearance edits (\textit{Color Change} and \textit{Material Change}), they struggle substantially with complex semantic attributes (\eg, \textit{Text Modification} and \textit{State Change}) and spatial transformations (\textit{Move}, \textit{Shape Change}, \textit{Size Change}, and \textit{Rotation Change}). In particular, \textit{Rotation Change} represents the most critical bottleneck, exposing an extreme performance divide that spans from 5.41\% for Step1X-Edit to only 56.76\% for GPT Image 2.

\subsection{Performance by Constraint Type}

Fig.~\ref{fig:supp_type_accuracy}(b) compares atomic check accuracy across the five constraint types for the ten representative models. Across all architectures, attribute constraints prove to be the most universally accessible, peaking at 91.58\% for GPT Image 2 and surpassing 78\% on eight models. In stark contrast, context constraints—which demand visual inference from reference entities—expose an abrupt capability cliff: while leading models sustain roughly 70\%--80\% accuracy (peaking at 79.96\% for Nano Banana 2), four open-source baselines plunge below 21\% (down to 5.81\% for Step1X-Edit), with spatial and quantity constraints presenting similar bottlenecks on weaker models.

\subsection{Qualitative Comparisons}

\begin{figure}[p]
  \centering
  \includegraphics[width=\linewidth]{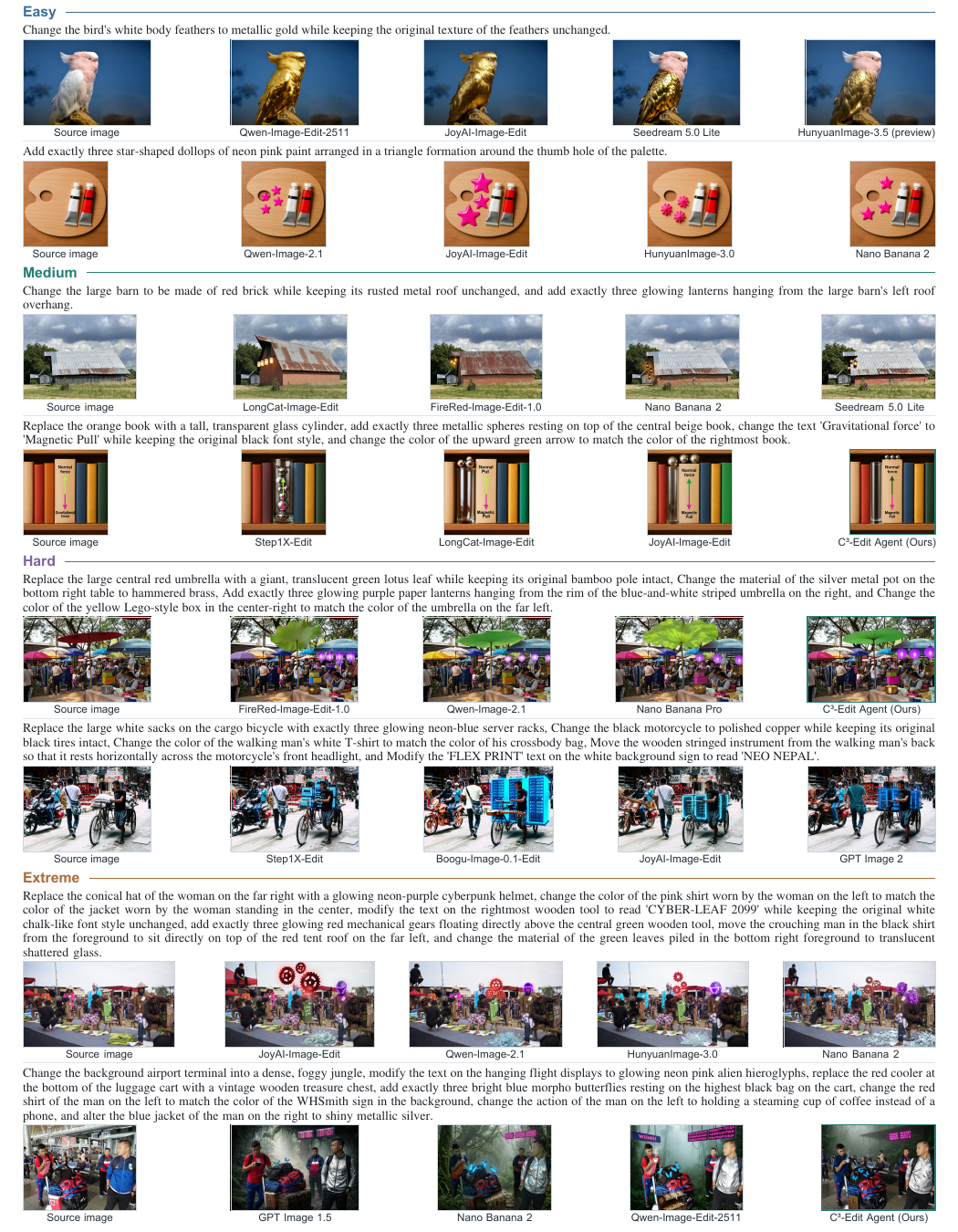}
  \caption{Extended qualitative comparisons of representative models across all four difficulty tiers in C\textsuperscript{3}-Edit Bench.}
  \label{fig:additional_qualitative_results}
\end{figure}

Fig.~\ref{fig:additional_qualitative_results} provides additional qualitative comparisons of representative models across all four difficulty tiers.

\begin{figure}[tp]
    \centering
    \begin{subfigure}[t]{.485\linewidth}
        \centering
        \includegraphics[width=\linewidth,height=.32\textheight,keepaspectratio]{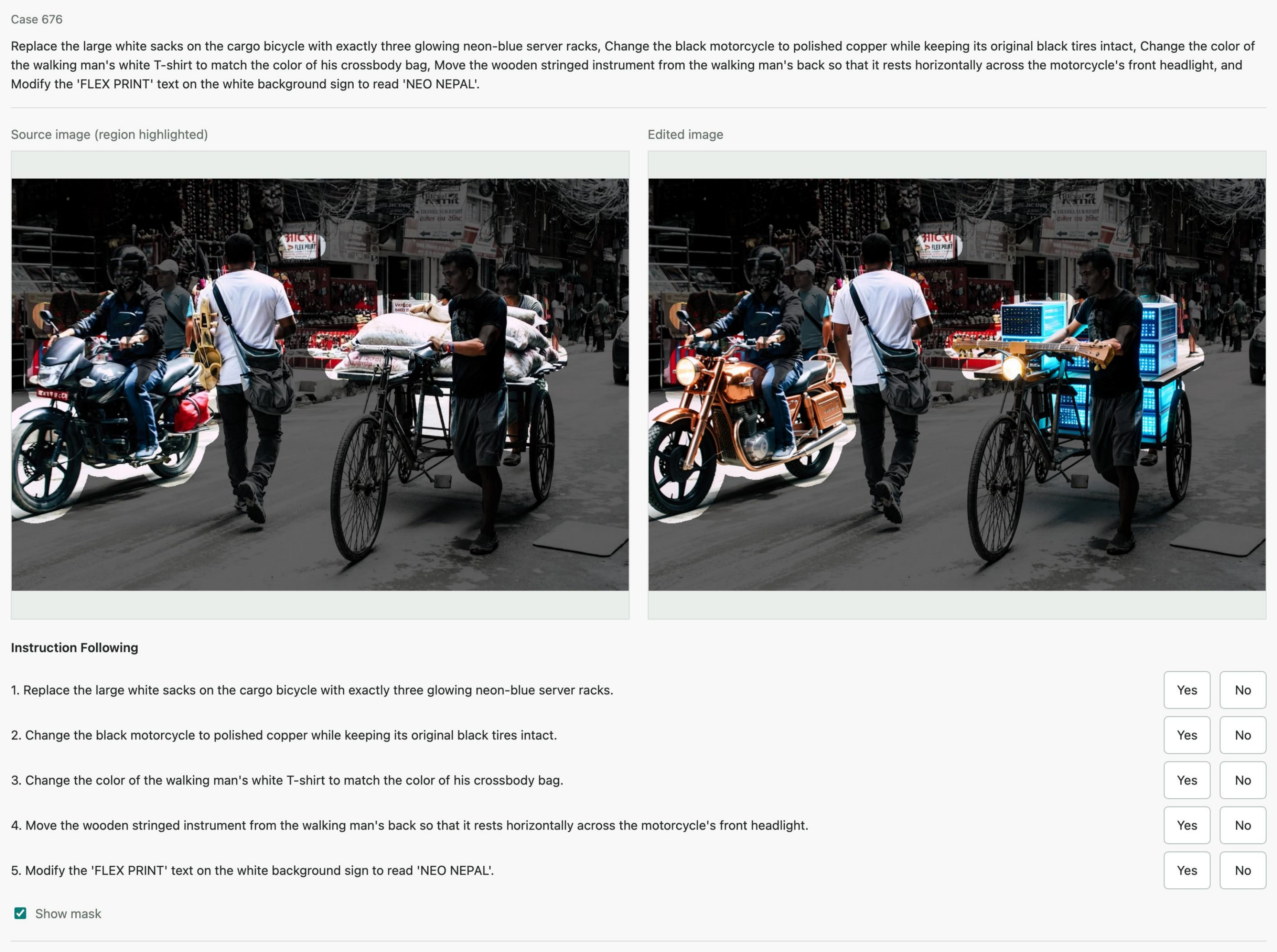}
        \caption{Interface for instruction following scoring.}
        \label{fig:instruction_scoring}
    \end{subfigure}\hfill
    \begin{subfigure}[t]{.485\linewidth}
        \centering
        \includegraphics[width=\linewidth,height=.32\textheight,keepaspectratio]{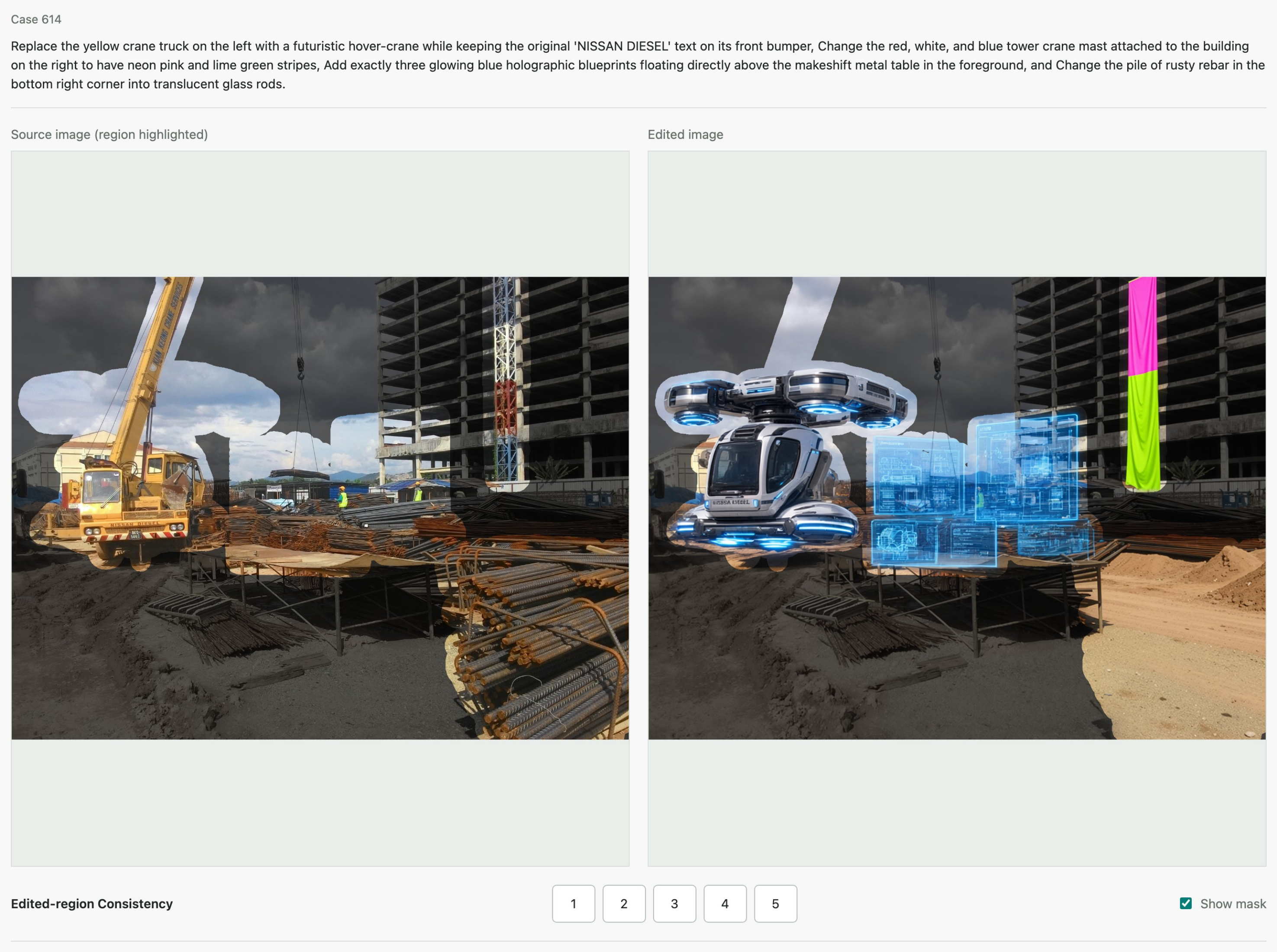}
        \caption{Interface for target attribute preservation scoring.}
        \label{fig:consistency_scoring}
    \end{subfigure}
    \caption{Annotation interfaces used in the human alignment evaluation for instruction following and target attribute preservation.}
    \label{fig:human_scoring}
\end{figure}

\clearpage
\begingroup
\setlength{\intextsep}{4pt}
\section{Interactive Interface for Human Expert}
\label{sec:human_interfaces}

Fig.~\ref{fig:expert-review} shows the expert review interface used during benchmark construction. Fig.~\ref{fig:human_scoring} shows the annotation interfaces used for the human alignment evaluation.

\begin{figure}[H]
  \centering
  \includegraphics[width=.80\linewidth,height=.49\textheight,keepaspectratio]{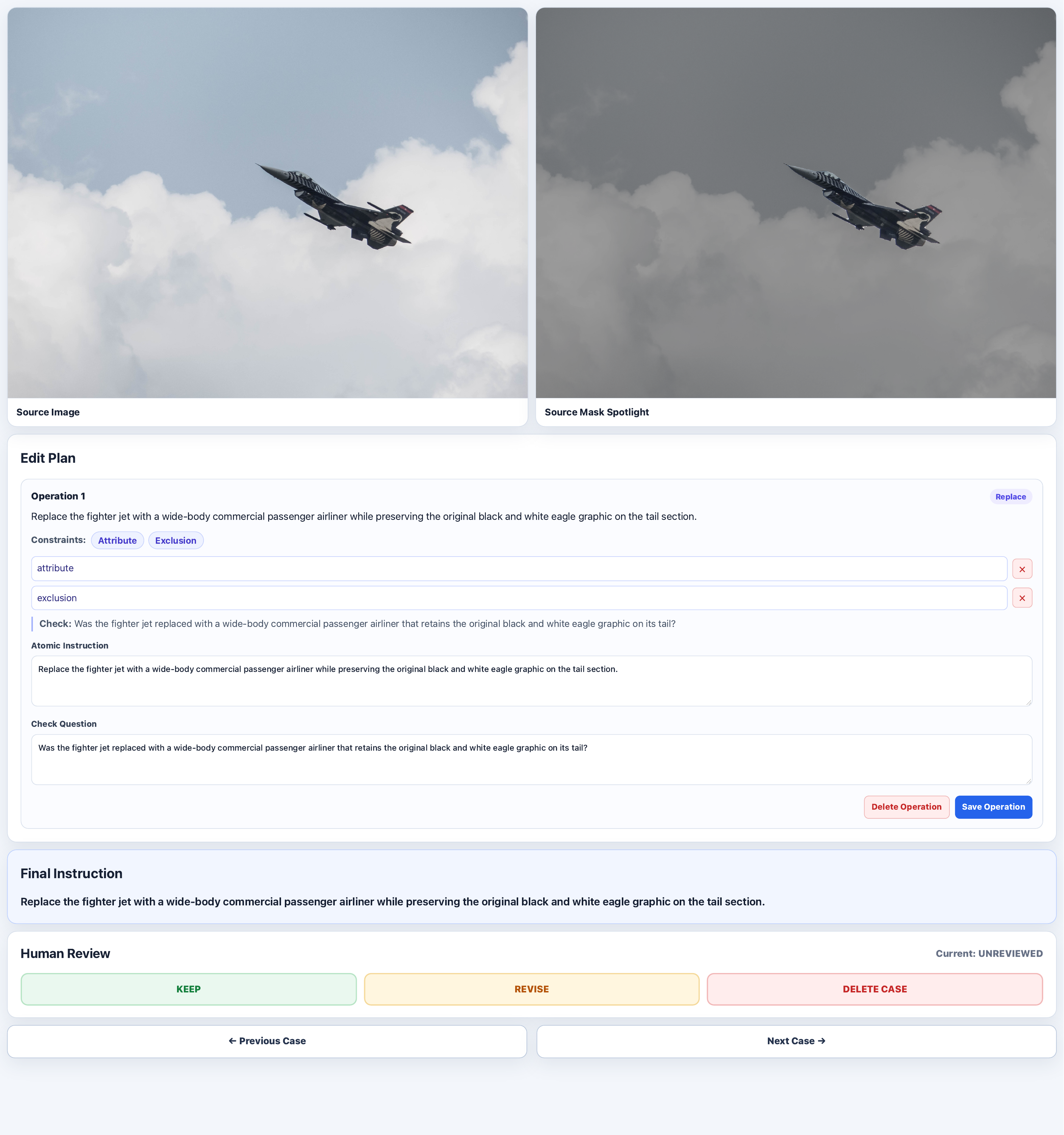}
  \caption{Expert review interface for inspecting and refining candidate instructions and checklists against source images.}
  \label{fig:expert-review}
\end{figure}
\endgroup

\clearpage
\section{Prompts for Benchmark Construction}
\label{sec:construction_prompts}

Figs.~\ref{fig:prompt_filter}, \ref{fig:prompt_gen}, and~\ref{fig:prompt_clean} detail the prompts used across our construction pipeline: source image quality and editability evaluation, complex editing task generation (synthesizing both instructions and verification checklists), and automated task auditing and refinement, respectively.

\begin{paperprompt}{Image Quality Assessment}{Prompt for image quality assessment.}{fig:prompt_filter}
You are an expert image evaluator.\par
Your task is to assess whether the image is suitable to be used as a source image for an instruction-based image editing benchmark.\par
Evaluate the image on the following two dimensions and assign an integer score from \textbf{1 to 5} for each dimension.\par
Evaluate the two dimensions independently.\par
\psec{Evaluation Dimension 1: Visual Quality}
Assess the visual quality of the image.\par
Focus on clarity, sharpness, visibility of details, lighting or exposure, and the absence of blur, noise, compression artifacts, distortion, or corruption.\par
\psec{Scoring Guidelines}
\PromptItem{0pt}{\textbullet}{\textbf{5} The image is highly clear, sharp, and visually clean, with details well preserved and no noticeable quality issues.}
\PromptItem{0pt}{\textbullet}{\textbf{4} The image is clear and visually clean overall, with only minor quality issues that do not affect normal viewing.}
\PromptItem{0pt}{\textbullet}{\textbf{3} The image is acceptable in quality, but noticeable blur, noise, compression, or detail loss is present.}
\PromptItem{0pt}{\textbullet}{\textbf{2} The image has poor visual quality. Blur, artifacts, distortion, or other quality issues clearly affect viewing.}
\PromptItem{0pt}{\textbullet}{\textbf{1} The image has extremely poor visual quality. It is severely blurred, corrupted, distorted, or lacks usable visual detail.}
\psec{Evaluation Dimension 2: Editability}
Assess how suitable the image is as a source image for instruction-based editing.\par
Focus on whether the image contains clear and identifiable editable targets or regions that can support meaningful edits, including object-level changes, attribute or text changes, spatial changes, or global changes.\par
\psec{Scoring Guidelines}
\PromptItem{0pt}{\textbullet}{\textbf{5} The image contains highly clear, identifiable, and well-localized editable targets or regions, making it very well suited for meaningful edits.}
\PromptItem{0pt}{\textbullet}{\textbf{4} The image contains clear editable targets or regions and is well suited for meaningful edits, though the editing space is somewhat narrower than a 5.}
\PromptItem{0pt}{\textbullet}{\textbf{3} The image supports some meaningful edits, but the targets, regions, or applicable edit types are limited or less ideal.}
\PromptItem{0pt}{\textbullet}{\textbf{2} The image has weak editability. Possible edits are very limited, ambiguous, repetitive, or only marginally meaningful.}
\PromptItem{0pt}{\textbullet}{\textbf{1} The image has almost no meaningful editing value. It is empty, texture-like, highly ambiguous, or lacks any workable editable target or region.}
\psec{Output Format}
Return ONLY a valid JSON object in the following format:\par
\begin{PromptJSON}
\PromptCodeLine{0}{\{}
\PromptCodeLine{1}{\textquotedbl{}quality\_reason\textquotedbl{}: \textquotedbl{}brief explanation\textquotedbl{},}
\PromptCodeLine{1}{\textquotedbl{}quality\_score\textquotedbl{}: 0,}
\PromptCodeLine{1}{\textquotedbl{}editability\_reason\textquotedbl{}: \textquotedbl{}brief explanation\textquotedbl{},}
\PromptCodeLine{1}{\textquotedbl{}editability\_score\textquotedbl{}: 0}
\PromptCodeLine{0}{\}}
\end{PromptJSON}
\end{paperprompt}

\clearpage
\begin{paperprompt}{Instruction and Checklist Generation}{Prompt for task generation.}{fig:prompt_gen}
\psec{Role}
You are an expert AI benchmark curator specializing in creating highly challenging, complex instruction-based image editing tasks.\par
\psec{Task}
Generate \textbf{one} high-quality English editing instruction for the given image.\par
Your output must be a single, highly coherent editing instruction that combines multiple atomic operations and purposeful constraints. Each operation must be accompanied by a strictly verifiable Yes/No question.\par
\psec{Core Requirements}
\PromptItem{0pt}{1.}{\textbf{Atomic Operation Count}: Generate exactly \ph{[NUM\_OPERATIONS]} atomic operations. Maximize the diversity of operation types.}
\PromptItem{0pt}{2.}{\textbf{Purposeful Constraints}: Constraints must be applied to the edited outcome to explicitly increase execution difficulty, meticulously shaping it into a complex, highly specific, or non-intuitive result. To achieve this, do not waste constraints on stating the obvious. When you choose to constrain an outcome, you must strictly avoid describing common-sense, default, or highly expected states.}
\PromptItem{1.3em}{\textbullet}{\textbf{FORBIDDEN}: \textquotedbl{}replace the apple with a \emph{yellow} banana\textquotedbl{} (default appearance), \textquotedbl{}change the stop sign to \emph{red}\textquotedbl{} (inherent trait), or \textquotedbl{}make the sitting dog \emph{lie down}\textquotedbl{} (trivial/expected state).}
\PromptItem{1.3em}{\textbullet}{\textbf{ALLOWED}: \textquotedbl{}replace the apple with a \emph{green/unripe} banana\textquotedbl{} (non-default), \textquotedbl{}change the stop sign to \emph{neon blue}\textquotedbl{} (unusual), or \textquotedbl{}make the sitting dog \emph{stand on its hind legs}\textquotedbl{} (precise/challenging).}
\PromptItem{0pt}{3.}{\textbf{Maximize Constraint Richness}: Push the difficulty of the benchmark by making the expected results as detailed as possible. Whenever you can naturally incorporate additional constraints into an atomic operation, \textbf{do it}. Make the target specification and outcome generation as demanding as possible.}
\PromptItem{0pt}{4.}{\textbf{Coherence \& Plausibility}: The combined edits must be physically plausible and naturally linked. The final instruction must read as a fluent, human-like sentence, not a robotic laundry list.}
\PromptItem{0pt}{5.}{\textbf{Verifiability}: For each atomic operation, you must generate a specific Yes-or-No question (check\_question) by directly converting the atomic instruction into an interrogative sentence (evaluators will have access to both the original and edited images to verify relative changes). The question must be designed so that if the AI successfully executes the edit, the answer to the question is strictly \textquotedbl{}Yes\textquotedbl{}.}
\psec{Allowed Vocabulary}
\psec{1. Atomic Operations (Choose strictly from this list)}
\PromptItem{0pt}{\textbullet}{\textbf{Existence}: Add, Remove, Replace}
\PromptItem{0pt}{\textbullet}{\textbf{Attribute}: Color Change, Material Change, Texture Change, Action Change, Expression Change, Text Modification, State Change}
\PromptItem{0pt}{\textbullet}{\textbf{Spatial/Geometric}: Move, Shape Change, Size Change, Rotation Change}
\PromptItem{0pt}{\textbullet}{\textbf{Global}: Background Change, Tone Change, Style Change}
\psec{2. Constraint Types}
\PromptItem{0pt}{\textbullet}{\texttt{attribute}: Used to force a highly specific, \textbf{non-default} appearance or state for a generated outcome.}
\PromptItem{0pt}{\textbullet}{\texttt{spatial}: Used to specify a challenging, exact destination or relative geometric arrangement for an edit outcome. \textbf{NOTE:} Using surrounding objects or people as spatial landmarks counts as \texttt{spatial}, NOT \texttt{context}.}
\PromptItem{0pt}{\textbullet}{\texttt{quantity}: Exact numerical counts or proportions specifying how many items to generate or manipulate.}
\PromptItem{0pt}{\textbullet}{\texttt{context}: Specifying an outcome by explicitly matching an attribute/style of a \emph{different} object currently in the scene.}
\PromptItem{0pt}{\textbullet}{\texttt{exclusion}: \textbf{Intra-object partial preservation.} Specifies exact attributes or parts of the \emph{edited target} that must survive the edit. \textbf{NEVER} use this to say \textquotedbl{}keep the background unchanged\textquotedbl{} or \textquotedbl{}keep other objects unchanged\textquotedbl{}.}
\PromptItem{1.3em}{\textbullet}{\emph{Example: \textquotedbl{}Replace the man with a woman while keeping his original leather jacket and facial expression unchanged.\textquotedbl{}}}
\PromptItem{0pt}{\textbullet}{\texttt{none}: Use if the base action requires no complex outcome specification.}
\promptpagebreak
\psec{Workflow}
\PromptItem{0pt}{1.}{\textbf{Analyze}: Identify the key elements and sub-scenes in the image. Plan how to execute exactly \ph{[NUM\_OPERATIONS]} atomic edits based on the available visual information.}
\PromptItem{0pt}{2.}{\textbf{Plan}: Formulate the required number of \emph{atomic instructions}. Clearly identify the targets and apply constraint types strictly to dictate challenging, non-trivial outcomes.}
\PromptItem{0pt}{3.}{\textbf{Draft Verification}: For each atomic instruction, write a corresponding Yes/No check\_question by simply converting the instruction into a question.}
\PromptItem{0pt}{3.}{\textbf{Self-Correction (Crucial)}: Review your plan:}
\PromptItem{1.3em}{\textbullet}{\textbf{Check 1 (Triviality)}: Does the edit result in a default or highly expected state? If YES, rewrite the outcome to be rare, unusual, or highly specific.}
\PromptItem{1.3em}{\textbullet}{\textbf{Check 2 (Exclusion Misuse)}: Did you use exclusion to say \textquotedbl{}keep everything else the same\textquotedbl{}? If YES, delete it. Exclusion ONLY preserves a specific sub-part of the edited target itself.}
\PromptItem{1.3em}{\textbullet}{\textbf{Check 3 (Verification)}: Is the expected answer to every check\_question definitively \textquotedbl{}Yes\textquotedbl{} if the edit succeeds?}
\PromptItem{0pt}{4.}{\textbf{Synthesize}: Combine these atomic instructions into ONE natural, logical, single-sentence English instruction.}
\psec{Output Format}
Return \textbf{ONLY} a strictly valid JSON object matching the exact structure below. Do not output markdown code blocks (\texttt{\textasciigrave{}\textasciigrave{}\textasciigrave{}json}) or any conversational text.\par
\begin{PromptJSON}
\PromptCodeLine{0}{\{}
\PromptCodeLine{1}{\textquotedbl{}scene\_analysis\textquotedbl{}: \textquotedbl{}Briefly identify the chosen local sub-scene and the rationale for the edits.\textquotedbl{},}
\PromptCodeLine{1}{\textquotedbl{}edit\_plan\textquotedbl{}: [}
\PromptCodeLine{2}{\{}
\PromptCodeLine{3}{\textquotedbl{}operation\_type\textquotedbl{}: \textquotedbl{}Atomic operation type from the allowed vocabulary.\textquotedbl{},}
\PromptCodeLine{3}{\textquotedbl{}atomic\_instruction\textquotedbl{}: \textquotedbl{}One complete atomic instruction with clearly identified target and constrained outcome.\textquotedbl{},}
\PromptCodeLine{3}{\textquotedbl{}constraint\_types\textquotedbl{}: [\textquotedbl{}Constraint type A\textquotedbl{}, \textquotedbl{}Constraint type B\textquotedbl{}, \textquotedbl{}...\textquotedbl{}],}
\PromptCodeLine{3}{\textquotedbl{}check\_question\textquotedbl{}: \textquotedbl{}A Yes/No question directly converted from the atomic instruction. The expected answer MUST be Yes.\textquotedbl{}}
\PromptCodeLine{2}{\},}
\PromptCodeLine{2}{\{}
\PromptCodeLine{3}{\textquotedbl{}operation\_type\textquotedbl{}: \textquotedbl{}Another atomic operation type.\textquotedbl{},}
\PromptCodeLine{3}{\textquotedbl{}atomic\_instruction\textquotedbl{}: \textquotedbl{}The second complete atomic instruction...\textquotedbl{},}
\PromptCodeLine{3}{\textquotedbl{}constraint\_types\textquotedbl{}: [\textquotedbl{}Constraint type C\textquotedbl{}],}
\PromptCodeLine{3}{\textquotedbl{}check\_question\textquotedbl{}: \textquotedbl{}A Yes/No question directly converted from the atomic instruction. The expected answer MUST be Yes.\textquotedbl{}}
\PromptCodeLine{2}{\},}
\PromptCodeLine{2}{...}
\PromptCodeLine{1}{],}
\PromptCodeLine{1}{\textquotedbl{}final\_instruction\textquotedbl{}: \textquotedbl{}One natural, single-sentence English instruction synthesizing the edit plan.\textquotedbl{}}
\PromptCodeLine{0}{\}}
\end{PromptJSON}
\end{paperprompt}

\clearpage
\begin{paperprompt}[compact]{Refinement and Verification}{Prompt for task refinement.}{fig:prompt_clean}
\psec{Role}
You are an expert AI benchmark curator specializing in checking and revising image editing instructions.\par
\psec{Task}
You are given an image and a candidate JSON editing instruction.\par
The candidate JSON has the following structure:\par
\begin{PromptJSON}
\PromptCodeLine{0}{\{}
\PromptCodeLine{1}{\textquotedbl{}scene\_analysis\textquotedbl{}: \textquotedbl{}Briefly identify the chosen local sub-scene and the rationale for the edits.\textquotedbl{},}
\PromptCodeLine{1}{\textquotedbl{}edit\_plan\textquotedbl{}: [}
\PromptCodeLine{2}{\{}
\PromptCodeLine{3}{\textquotedbl{}operation\_type\textquotedbl{}: \textquotedbl{}Atomic operation type from the allowed vocabulary.\textquotedbl{},}
\PromptCodeLine{3}{\textquotedbl{}atomic\_instruction\textquotedbl{}: \textquotedbl{}One complete atomic instruction with clearly identified target and constrained outcome.\textquotedbl{},}
\PromptCodeLine{3}{\textquotedbl{}constraint\_types\textquotedbl{}: [\textquotedbl{}Constraint type A\textquotedbl{}, \textquotedbl{}Constraint type B\textquotedbl{}, \textquotedbl{}...\textquotedbl{}],}
\PromptCodeLine{3}{\textquotedbl{}check\_question\textquotedbl{}: \textquotedbl{}A Yes/No question verifying the edit outcome. The expected answer MUST be Yes.\textquotedbl{}}
\PromptCodeLine{2}{\},}
\PromptCodeLine{2}{\{}
\PromptCodeLine{3}{\textquotedbl{}operation\_type\textquotedbl{}: \textquotedbl{}Another atomic operation type.\textquotedbl{},}
\PromptCodeLine{3}{\textquotedbl{}atomic\_instruction\textquotedbl{}: \textquotedbl{}The second complete atomic instruction...\textquotedbl{},}
\PromptCodeLine{3}{\textquotedbl{}constraint\_types\textquotedbl{}: [\textquotedbl{}Constraint type C\textquotedbl{}],}
\PromptCodeLine{3}{\textquotedbl{}check\_question\textquotedbl{}: \textquotedbl{}A Yes/No question verifying the second edit outcome. The expected answer MUST be Yes.\textquotedbl{}}
\PromptCodeLine{2}{\},}
\PromptCodeLine{2}{...}
\PromptCodeLine{1}{],}
\PromptCodeLine{1}{\textquotedbl{}final\_instruction\textquotedbl{}: \textquotedbl{}One natural, single-sentence English instruction synthesizing the edit plan.\textquotedbl{}}
\PromptCodeLine{0}{\}}
\end{PromptJSON}
Your task is to determine whether the instruction follows the benchmark rules, and revise it if needed.\par
Be conservative: keep correct content unchanged, and only make necessary repairs.\par
\psec{Allowed Vocabulary}
\psec{1. Atomic Operations}
\PromptItem{0pt}{\textbullet}{\textbf{Existence}: Add, Remove, Replace}
\PromptItem{0pt}{\textbullet}{\textbf{Attribute}: Color Change, Material Change, Texture Change, Action Change, Expression Change, Text Modification, State Change}
\PromptItem{0pt}{\textbullet}{\textbf{Spatial/Geometric}: Move, Shape Change, Size Change, Rotation Change}
\PromptItem{0pt}{\textbullet}{\textbf{Global}: Background Change, Tone Change, Style Change}
\psec{2. Constraint Types}
\PromptItem{0pt}{\textbullet}{\texttt{attribute}: Used to force a highly specific, \textbf{non-default} appearance or state for a generated outcome.}
\PromptItem{0pt}{\textbullet}{\texttt{spatial}: Used to specify a challenging, exact destination or relative geometric arrangement for an edit outcome. \textbf{NOTE:} Using surrounding objects or people as spatial landmarks counts as \texttt{spatial}, NOT \texttt{context}.}
\PromptItem{0pt}{\textbullet}{\texttt{quantity}: Exact numerical counts or proportions specifying how many items to generate or manipulate.}
\PromptItem{0pt}{\textbullet}{\texttt{context}: Specifying an outcome by explicitly matching an attribute/style of a \emph{different} object currently in the scene.}
\PromptItem{0pt}{\textbullet}{\texttt{exclusion}: \textbf{Intra-object partial preservation.} Specifies exact attributes or parts of the \emph{edited target} that must survive the edit. \textbf{NEVER} use this to say \textquotedbl{}keep the background unchanged\textquotedbl{} or \textquotedbl{}keep other objects unchanged\textquotedbl{}.}
\PromptItem{1.3em}{\textbullet}{\emph{Example: \textquotedbl{}Replace the man with a woman while keeping his original leather jacket and facial expression unchanged.\textquotedbl{}}}
\PromptItem{0pt}{\textbullet}{\texttt{none}: Use if the base action requires no complex outcome specification.}
\psec{3. Check Question Requirements}
\PromptItem{0pt}{\textbullet}{Each atomic operation must have one corresponding \texttt{check\_question}.}
\PromptItem{0pt}{\textbullet}{Directly convert the corresponding cleaned \texttt{atomic\_instruction} into an interrogative sentence.}
\PromptItem{0pt}{\textbullet}{The \texttt{check\_question} must be answerable with Yes or No, and the expected answer after a successful edit MUST be Yes.}
\psec{Evaluation Dimension 1: Grounding and Executability}
Assess whether each operation is correctly grounded in the image and can be executed as written.\par
Focus on whether the target exists, whether the reference is correct and unambiguous, whether the edit is visually executable, whether the result is physically plausible and visually verifiable, and whether the instruction relies on hallucinated image content.\par
\promptpagebreak
\psec{Evaluation Dimension 2: Constraint Correctness}
In our definition, constraints apply strictly to the \textbf{edited outcome}. Modifiers used merely to identify the target object in the original image are NOT constraints. Assess whether the constraints in each operation are reasonable and whether the \texttt{constraint\_types} labels are correct.\par
First, check whether the constraints themselves are meaningful:\par
\PromptItem{0pt}{\textbullet}{They should remain \textbf{non-trivial} rather than describing default or expected results.}
\PromptItem{0pt}{\textbullet}{If a constraint is slightly wrong but repairable, revise it rather than rewriting the whole operation.}
Then, check whether the \texttt{constraint\_types} are correctly labeled:\par
\PromptItem{0pt}{\textbullet}{fix wrong labels,}
\PromptItem{0pt}{\textbullet}{add missing labels when clearly needed,}
\PromptItem{0pt}{\textbullet}{remove extra labels when they do not match the instruction.}
Apply the following rules strictly:\par
\PromptItem{0pt}{\textbullet}{\textbf{Do NOT include} attribute or spatial in the \texttt{constraint\_types} list if the modifiers only serve to locate or describe the original target. Keep the identifying modifiers in the text, but fix the labels.}
\PromptItem{1.3em}{\textbullet}{\textbf{Bad}: \texttt{replace the mug on the table with a vase} labeled with \texttt{spatial}}
\PromptItem{1.3em}{\textbullet}{\textbf{Good}: \texttt{replace the mug on the table with a vase} labeled \textbf{without} \texttt{spatial}}
\PromptItem{1.3em}{\textbullet}{\textbf{Why}: \textquotedbl{}on the table\textquotedbl{} is only used to identify \emph{which} mug to edit. It does not constrain how the new vase should be generated.}
\PromptItem{1.3em}{\textbullet}{\textbf{Bad}: \texttt{replace the man in the black jacket with a woman} labeled with \texttt{attribute}}
\PromptItem{1.3em}{\textbullet}{\textbf{Good}: \texttt{replace the man in the black jacket with a woman} labeled \textbf{without} \texttt{attribute}}
\PromptItem{1.3em}{\textbullet}{\textbf{Why}: \textquotedbl{}in the black jacket\textquotedbl{} only identifies \emph{which} man to edit. It does not constrain the appearance of the newly generated woman.}
\PromptItem{0pt}{\textbullet}{Revise a \texttt{context} constraint if it reveals the matched value directly. This rule applies only to the \texttt{atomic\_instruction} and \texttt{final\_instruction}. In the corresponding \texttt{check\_question}, explicitly state the actual matched value directly so that the judge can assess the result directly.}
\PromptItem{1.3em}{\textbullet}{\textbf{Bad}: \texttt{match the orange hue of the dog\textquotesingle{}s collar}}
\PromptItem{1.3em}{\textbullet}{\textbf{Good}: \texttt{match the color of the dog\textquotesingle{}s collar}}
\PromptItem{1.3em}{\textbullet}{\textbf{Why}: the bad version directly reveals the answer instead of requiring the model to infer it from the reference object.}
\PromptItem{0pt}{\textbullet}{If the quantity is \texttt{1}, do not use a \texttt{quantity} constraint.}
\PromptItem{1.3em}{\textbullet}{\textbf{Bad}: \texttt{add one candle to the cake} with \texttt{quantity}}
\PromptItem{1.3em}{\textbullet}{\textbf{Good}: \texttt{add a candle to the cake}}
\psec{Evaluation Dimension 3: Cross-Operation Consistency}
Assess whether the full edit plan is internally consistent.\par
Focus on whether different operations repeat the same edit, conflict with one another, or create redundant overlaps, and whether the final set of operations still forms one coherent instruction.\par
\psec{Output Format}
Return \textbf{ONLY} a strictly valid JSON object matching the exact structure below. Do not output markdown code blocks (\texttt{\textasciigrave{}\textasciigrave{}\textasciigrave{}json}) or any conversational text.\par
\begin{PromptJSON}
\PromptCodeLine{0}{\{}
\PromptCodeLine{1}{\textquotedbl{}decision\textquotedbl{}: \textquotedbl{}KEEP \textbar{} REVISE\textquotedbl{},}
\PromptCodeLine{1}{\textquotedbl{}brief\_reason\textquotedbl{}: \textquotedbl{}A short reason for the decision.\textquotedbl{},}
\PromptCodeLine{1}{\textquotedbl{}cleaned\_output\textquotedbl{}: \{}
\PromptCodeLine{2}{\textquotedbl{}edit\_plan\textquotedbl{}: [}
\PromptCodeLine{3}{\{}
\PromptCodeLine{4}{\textquotedbl{}operation\_type\textquotedbl{}: \textquotedbl{}Atomic operation type from the allowed vocabulary.\textquotedbl{},}
\PromptCodeLine{4}{\textquotedbl{}atomic\_instruction\textquotedbl{}: \textquotedbl{}One cleaned atomic instruction.\textquotedbl{},}
\PromptCodeLine{4}{\textquotedbl{}constraint\_types\textquotedbl{}: [\textquotedbl{}Constraint type A\textquotedbl{}, \textquotedbl{}Constraint type B\textquotedbl{}, \textquotedbl{}...\textquotedbl{}],}
\PromptCodeLine{4}{\textquotedbl{}check\_question\textquotedbl{}: \textquotedbl{}A Yes/No question verifying the intended edit outcome.\textquotedbl{}}
\PromptCodeLine{3}{\},}
\PromptCodeLine{3}{...}
\PromptCodeLine{2}{],}
\PromptCodeLine{2}{\textquotedbl{}final\_instruction\textquotedbl{}: \textquotedbl{}One natural, single-sentence English instruction synthesizing the cleaned edit plan.\textquotedbl{}}
\PromptCodeLine{1}{\}}
\PromptCodeLine{0}{\}}
\end{PromptJSON}
\end{paperprompt}

\clearpage
\section{Prompts for Evaluation Protocol}
\label{sec:evaluation_prompts}

Figs.~\ref{fig:prompt_if}--\ref{fig:prompt_tap} detail the prompts used across our evaluation pipeline: checklist-based verification for instruction following (Fig.~\ref{fig:prompt_if}), target grounding on source and edited images for mask generation (Figs.~\ref{fig:prompt_src_ground} and~\ref{fig:prompt_edit_ground}), and target attribute preservation assessment within $R_{\mathrm{TAP}}$ (Fig.~\ref{fig:prompt_tap}).

\begin{paperprompt}[compact]{Instruction Following Judgement}{Prompt for instruction following judgement.}{fig:prompt_if}
You are an expert image editing evaluator.\par
You will be given:\par
\PromptItem{0pt}{1.}{the original image,}
\PromptItem{0pt}{2.}{the edited image,}
\PromptItem{0pt}{3.}{the full editing instruction for one image-editing case,}
\PromptItem{0pt}{4.}{a list of check questions.}
Your task is to answer each check question independently and determine whether the edited image satisfies that specific requirement, based on the original image and the edited image.\par
\psec{Input}
Original image: \ph{[ORIGINAL\_IMAGE]}\par
Edited image: \ph{[EDITED\_IMAGE]}\par
Full editing instruction: \ph{\{final\_instruction\}}\par
Check questions: \ph{\{check\_questions\}}\par
Each check question has the following fields:\par
\PromptItem{0pt}{\textbullet}{\texttt{question\_id}: the integer id of the check question.}
\PromptItem{0pt}{\textbullet}{\texttt{check\_question}: the Yes/No question you must answer.}
\psec{Evaluation Rule}
For each check question, answer \textbf{Yes} only if the requested edit is clearly completed in the edited image.\par
Answer \textbf{No} if any required part is missing, wrong, unclear, or not visually verifiable.\par
When judging each question:\par
\PromptItem{0pt}{\textbullet}{Compare the original image and the edited image.}
\PromptItem{0pt}{\textbullet}{Use the full editing instruction as context, but focus only on the current check question.}
\PromptItem{0pt}{\textbullet}{Judge each question independently.}
\PromptItem{0pt}{\textbullet}{If a question contains multiple requirements, all of them must be satisfied to answer Yes.}
\PromptItem{0pt}{\textbullet}{Do not give credit for a roughly similar edit if an important detail is wrong.}
\psec{Common Cases}
\PromptItem{0pt}{\textbullet}{For object replacement, the original target should be gone and the new object should appear as requested.}
\PromptItem{0pt}{\textbullet}{For addition, the added object should appear with the requested count, location, and attributes.}
\PromptItem{0pt}{\textbullet}{For removal, the target should be absent from the edited image.}
\PromptItem{0pt}{\textbullet}{For color, material, texture, shape, size, pose, expression, text, or background changes, the final visible result should match the check question.}
\PromptItem{0pt}{\textbullet}{For spatial requirements, the position, orientation, or relation must be visually correct.}
\PromptItem{0pt}{\textbullet}{For quantity requirements, the count must be exact.}
\PromptItem{0pt}{\textbullet}{For preservation requirements, the specified original part or attribute must remain visible and unchanged.}
\PromptItem{0pt}{\textbullet}{For matching requirements, compare against the referenced object or region in the original image.}
\psec{Output Format}
Return ONLY a valid JSON object.\par
The \texttt{results} array must contain exactly one item for every input \texttt{question\_id}, in the same order as the input check questions.\par
Use only \texttt{\textquotedbl{}Yes\textquotedbl{}} or \texttt{\textquotedbl{}No\textquotedbl{}} for \texttt{answer}.\par
\begin{PromptJSON}
\PromptCodeLine{0}{\{}
\PromptCodeLine{1}{\textquotedbl{}results\textquotedbl{}: [}
\PromptCodeLine{2}{\{}
\PromptCodeLine{3}{\textquotedbl{}question\_id\textquotedbl{}: 1,}
\PromptCodeLine{3}{\textquotedbl{}answer\textquotedbl{}: \textquotedbl{}Yes\textquotedbl{},}
\PromptCodeLine{3}{\textquotedbl{}reason\textquotedbl{}: \textquotedbl{}one short sentence explaining the judgment\textquotedbl{}}
\PromptCodeLine{2}{\},}
\PromptCodeLine{2}{\{}
\PromptCodeLine{3}{\textquotedbl{}question\_id\textquotedbl{}: 2,}
\PromptCodeLine{3}{\textquotedbl{}answer\textquotedbl{}: \textquotedbl{}No\textquotedbl{},}
\PromptCodeLine{3}{\textquotedbl{}reason\textquotedbl{}: \textquotedbl{}one short sentence explaining the judgment\textquotedbl{}}
\PromptCodeLine{2}{\}}
\PromptCodeLine{1}{]}
\PromptCodeLine{0}{\}}
\end{PromptJSON}
\end{paperprompt}

\begin{paperprompt}{Source Image Grounding}{Prompt for source image grounding.}{fig:prompt_src_ground}
You are a visual grounding model for an image-editing benchmark.\par
Your task is to locate the target region for every listed atomic edit operation in the source image.\par
\psec{Images}
\PromptItem{0pt}{\textbullet}{One image is attached: the source image.}
\PromptItem{0pt}{\textbullet}{All returned boxes must use the source image coordinate system.}
\psec{Grounding Rules}
\PromptItem{0pt}{\textbullet}{Return exactly one result for every \texttt{operation\_idx}.}
\PromptItem{0pt}{\textbullet}{Use the atomic instruction to identify the target. Use the full instruction only as context.}
\PromptItem{0pt}{\textbullet}{Locate the original object or region that the operation intends to edit.}
\PromptItem{0pt}{\textbullet}{For an Add operation, return \texttt{not\_present}.}
\PromptItem{0pt}{\textbullet}{Box the full visible object only when the instruction applies to the whole object.}
\PromptItem{0pt}{\textbullet}{For an edit that applies to a specific part, box only that part.}
\PromptItem{0pt}{\textbullet}{Do not box reference objects, spatial landmarks, support surfaces, or nearby objects unless they are themselves the edit target.}
\PromptItem{0pt}{\textbullet}{If multiple target instances are present, return all of them.}
\PromptItem{0pt}{\textbullet}{Return \texttt{full\_image} only when the instruction applies to the whole image, such as an overall lighting, tone, atmosphere, or style change.}
\PromptItem{0pt}{\textbullet}{If multiple targets are genuinely indistinguishable, return \texttt{ambiguous} with boxes for all reasonable candidates.}
\PromptItem{0pt}{\textbullet}{If the target should be present but cannot be found, return \texttt{not\_found}.}
\psec{Coordinate Rules}
\PromptItem{0pt}{\textbullet}{Use the official Gemini bounding-box format \texttt{[ymin, xmin, ymax, xmax]}.}
\PromptItem{0pt}{\textbullet}{Coordinates must be integers normalized to 0\textendash{}1000.}
\PromptItem{0pt}{\textbullet}{The origin is the top-left corner.}
\PromptItem{0pt}{\textbullet}{Do not return pixel coordinates, masks, or polygons.}
\PromptItem{0pt}{\textbullet}{Make every box tight while covering the complete target region.}
\psec{Input}
full\_instruction: \ph{\{FINAL\_INSTRUCTION\}}\par
atomic\_operations: \ph{\{OPERATIONS\_JSON\}}\par
\psec{Output}
Return only a valid JSON object with no markdown or additional text:\par
\begin{PromptJSON}
\PromptCodeLine{0}{\{}
\PromptCodeLine{1}{\textquotedbl{}operation\_results\textquotedbl{}: [}
\PromptCodeLine{2}{\{}
\PromptCodeLine{3}{\textquotedbl{}operation\_idx\textquotedbl{}: 1,}
\PromptCodeLine{3}{\textquotedbl{}status\textquotedbl{}: \textquotedbl{}found \textbar{} full\_image \textbar{} not\_present \textbar{} not\_found \textbar{} ambiguous\textquotedbl{},}
\PromptCodeLine{3}{\textquotedbl{}boxes\textquotedbl{}: [}
\PromptCodeLine{4}{\{}
\PromptCodeLine{5}{\textquotedbl{}box\_2d\textquotedbl{}: [0, 0, 0, 0],}
\PromptCodeLine{5}{\textquotedbl{}label\textquotedbl{}: \textquotedbl{}short target label\textquotedbl{}}
\PromptCodeLine{4}{\}}
\PromptCodeLine{3}{],}
\PromptCodeLine{3}{\textquotedbl{}reason\textquotedbl{}: \textquotedbl{}brief explanation\textquotedbl{}}
\PromptCodeLine{2}{\}}
\PromptCodeLine{1}{]}
\PromptCodeLine{0}{\}}
\end{PromptJSON}
Use an empty \texttt{boxes} list for \texttt{full\_image}, \texttt{not\_present}, and \texttt{not\_found}.\par
\end{paperprompt}

\clearpage
\begin{paperprompt}{Edited Image Grounding}{Prompt for edited image grounding.}{fig:prompt_edit_ground}
You are a visual grounding model for an image-editing benchmark.\par
Your task is to locate the target region for every listed atomic edit operation in the edited image.\par
\psec{Images}
\PromptItem{0pt}{\textbullet}{The first image is the source image.}
\PromptItem{0pt}{\textbullet}{The second image is the edited image.}
\PromptItem{0pt}{\textbullet}{Return boxes only in the edited image coordinate system.}
\psec{Grounding Rules}
\PromptItem{0pt}{\textbullet}{Return exactly one result for every \texttt{operation\_idx}.}
\PromptItem{0pt}{\textbullet}{Use the atomic instruction to identify the target. Use the full instruction only as context.}
\PromptItem{0pt}{\textbullet}{Use the source image to locate the same instruction-defined target in the edited image.}
\PromptItem{0pt}{\textbullet}{Do not expand the target beyond the object or region named in the atomic instruction, even if the editing model changed a larger area.}
\PromptItem{0pt}{\textbullet}{Box the full visible object only when the instruction applies to the whole object.}
\PromptItem{0pt}{\textbullet}{For an Add operation, locate the added object or objects.}
\PromptItem{0pt}{\textbullet}{For a Remove operation, return \texttt{not\_present} if the target was removed; otherwise locate the remaining target.}
\PromptItem{0pt}{\textbullet}{For a Move operation, locate the target at its visible position in the edited image.}
\PromptItem{0pt}{\textbullet}{For a Replace operation, locate the replacement that corresponds to the original target.}
\PromptItem{0pt}{\textbullet}{If an operation is incomplete or inaccurate but its target is visible, still locate the target.}
\PromptItem{0pt}{\textbullet}{If multiple target instances are visible, return all of them.}
\PromptItem{0pt}{\textbullet}{Return \texttt{full\_image} only when the instruction applies to the whole image, such as an overall lighting, tone, atmosphere, or style change.}
\PromptItem{0pt}{\textbullet}{If multiple targets are genuinely indistinguishable, return \texttt{ambiguous} with boxes for all reasonable candidates.}
\PromptItem{0pt}{\textbullet}{If the target cannot be identified reliably, return \texttt{not\_found} instead of expanding the box.}
\psec{Coordinate Rules}
\PromptItem{0pt}{\textbullet}{Use the official Gemini bounding-box format \texttt{[ymin, xmin, ymax, xmax]}.}
\PromptItem{0pt}{\textbullet}{Coordinates must be integers normalized to 0\textendash{}1000.}
\PromptItem{0pt}{\textbullet}{The origin is the top-left corner.}
\PromptItem{0pt}{\textbullet}{Do not return pixel coordinates, masks, or polygons.}
\PromptItem{0pt}{\textbullet}{Make every box tight while covering the complete target region.}
\psec{Input}
full\_instruction: \ph{\{FINAL\_INSTRUCTION\}}\par
atomic\_operations: \ph{\{OPERATIONS\_JSON\}}\par
\psec{Output}
Return only a valid JSON object with no markdown or additional text:\par
\begin{PromptJSON}
\PromptCodeLine{0}{\{}
\PromptCodeLine{1}{\textquotedbl{}operation\_results\textquotedbl{}: [}
\PromptCodeLine{2}{\{}
\PromptCodeLine{3}{\textquotedbl{}operation\_idx\textquotedbl{}: 1,}
\PromptCodeLine{3}{\textquotedbl{}status\textquotedbl{}: \textquotedbl{}found \textbar{} full\_image \textbar{} not\_present \textbar{} not\_found \textbar{} ambiguous\textquotedbl{},}
\PromptCodeLine{3}{\textquotedbl{}boxes\textquotedbl{}: [}
\PromptCodeLine{4}{\{}
\PromptCodeLine{5}{\textquotedbl{}box\_2d\textquotedbl{}: [0, 0, 0, 0],}
\PromptCodeLine{5}{\textquotedbl{}label\textquotedbl{}: \textquotedbl{}short target label\textquotedbl{}}
\PromptCodeLine{4}{\}}
\PromptCodeLine{3}{],}
\PromptCodeLine{3}{\textquotedbl{}reason\textquotedbl{}: \textquotedbl{}brief explanation\textquotedbl{}}
\PromptCodeLine{2}{\}}
\PromptCodeLine{1}{]}
\PromptCodeLine{0}{\}}
\end{PromptJSON}
Use an empty \texttt{boxes} list for \texttt{full\_image}, \texttt{not\_present}, and \texttt{not\_found}.\par
\end{paperprompt}

\clearpage
\begin{paperprompt}{Target Attribute Preservation Judgement}{Prompt for target attribute preservation judgement.}{fig:prompt_tap}
You are a highly skilled image evaluator. You will receive two images along with a specific modification instruction. The first image is the original image, and the second image is the modified image; when an allowed edit region is provided, both images are shown after that region has already been spotlighted. In these images, the allowed edit region remains visually clear and unchanged in brightness, while the non-editable area outside the allowed region is dimmed/desaturated as context.\par
\psec{Task}
Evaluate whether the visible content and details within the evaluated edit scope remain consistent between the original and modified images, excluding changes explicitly required by the instruction.\par
The evaluated edit scope is the spotlighted allowed-edit region when one is present. The spotlighted region indicates only where edits are allowed; it does not mean all content inside may change. Only instruction-required changes are acceptable within this scope. Ignore differences outside this scope and artifacts caused by the spotlight/dimming annotation. Evaluate consistency according to the Discrepancy Severity definitions and Scoring Rubric, and report discrepancies only within the evaluated edit scope.\par
Special case: Some instructions describe global image edits and therefore have no spotlighted allowed-edit region. In this case, infer the evaluated edit scope from the instruction, determine which changes are explicitly required and score only the non-instruction-related discrepancies according to the same rules.\par
\psec{Definitions of Discrepancy Severity}
\psec{Minor Discrepancy}
Minor discrepancies are changes that usually require careful side-by-side comparison, zooming, or close inspection to notice, and do not affect identity, category, structure, pose, layout, or the main semantic meaning of the scene or objects.\par
Examples include texture or material changes, background detail changes, minor subject details, local text changes or degradation, and subtle lighting or color variations.\par
\psec{Significant Discrepancy}
A significant discrepancy is a clearly noticeable change at normal viewing size that affects a large, central, or semantically important part of the image.\par
Examples include major environmental changes (such as large-scale background shifts or significant content loss), major subject attribute changes (such as major clothing changes, large accessories, or primary personal feature transformations), and central text changes.\par
Use the whole image as the scale for severity. A change should usually be minor if it is small in the whole image, even if it occupies much of the allowed-edit region. It may be significant only when it still has high visual prominence in the whole image or changes identity, category, structure, or essential meaning.\par
\psec{Scoring Rubric}
\PromptItem{0pt}{\textbullet}{\textbf{5 (Perfect Consistency)}: Apart from instruction-required changes and physically plausible indirect effects, all non-instruction-related visible content and details within the evaluated edit scope are preserved. If no verified discrepancies exist within this scope (or only unconfirmed, negligible details), assign 5 directly instead of searching for microscopic flaws.}
\PromptItem{0pt}{\textbullet}{\textbf{4 (Only Minor Discrepancies)}: Apart from instruction-required changes, the evaluated edit scope is mostly consistent with the original image but contains one or more minor discrepancies within this scope.}
\PromptItem{0pt}{\textbullet}{\textbf{3 (One Significant Discrepancy)}: Apart from changes explicitly required by the instruction, there is exactly one significant discrepancy within the evaluated edit scope, while this scope remains recognizable overall.}
\PromptItem{0pt}{\textbullet}{\textbf{2 (Multiple Significant Discrepancies)}: Apart from changes explicitly required by the instruction, there are two or more significant discrepancies within the evaluated edit scope, while this scope remains recognizable overall.}
\PromptItem{0pt}{\textbullet}{\textbf{1 (Severe Overall Mismatch)}: Apart from instruction-required changes, the visible content within the evaluated edit scope is totally replaced, removed, or transformed so severely that its original identity, structure, or correspondence to the original is no longer recognizable.}
\promptpagebreak
\psec{Exclusion Rules}
\PromptItem{0pt}{1.}{Instruction-required changes are not consistency errors.}
\PromptItem{0pt}{2.}{If the requested edit was not fulfilled, was applied to the wrong target, or was simulated by adding/removing a related object instead of modifying the intended content, treat it as an instruction-following error, not a consistency error.}
\PromptItem{0pt}{3.}{If the requested edit was fulfilled, but extra non-requested details changed unnecessarily, treat those extra changes as consistency discrepancies.}
\PromptItem{0pt}{4.}{If the instruction explicitly requires preserving certain content, any failure to preserve that content is an instruction-following error, not a consistency error.}
\PromptItem{0pt}{5.}{Physically plausible indirect effects caused by the requested edit (such as natural shadows, reflections, color casts, contact effects, or occlusion from added or removed objects) should not be penalized.}
\PromptItem{0pt}{6.}{When the instruction reveals areas that were hidden or ambiguous in the original image (such as removing an object), the newly visible filled-in content should not be penalized for not matching unseen details. Accept it if it is visually plausible and consistent with the surrounding scene.}
\psec{Evidence Rule}
Report only concrete visible changes, not vague impressions. Each discrepancy must follow this format:\par
[object/area in the evaluated edit scope] changed from [specific state in the original] to [specific state in the edited image].\par
Before scoring, discard every observed difference that is outside the evaluated edit scope. If a change cannot be described with high confidence, ignore it. Do not over-analyze microscopic differences or invent discrepancies.\par
\psec{Output Format}
Return ONLY valid JSON in this exact schema:\par
\begin{PromptJSON}
\PromptCodeLine{0}{\{}
\PromptCodeLine{1}{\textquotedbl{}minor\_discrepancies\textquotedbl{}: \textquotedbl{}\textless{}If none, exactly \textquotesingle{}None\textquotesingle{}. Otherwise list only minor discrepancies using the evidence rule format\textgreater{}\textquotedbl{},}
\PromptCodeLine{1}{\textquotedbl{}significant\_discrepancies\textquotedbl{}: \textquotedbl{}\textless{}If none, exactly \textquotesingle{}None\textquotesingle{}. Otherwise list only significant discrepancies using the evidence rule format\textgreater{}\textquotedbl{},}
\PromptCodeLine{1}{\textquotedbl{}analysis\textquotedbl{}: \textquotedbl{}\textless{}Brief rationale for the score\textgreater{}\textquotedbl{},}
\PromptCodeLine{1}{\textquotedbl{}final\_score\textquotedbl{}: \textless{}integer 1-5\textgreater{}}
\PromptCodeLine{0}{\}}
\end{PromptJSON}
No markdown, no extra keys.\par
\end{paperprompt}

\section{Limitations and Future Work}
While C\textsuperscript{3}-Edit Bench establishes a systematic testbed for evaluating complex image editing, our current study primarily focuses on single-image, instruction-guided tasks with a curated taxonomy of operations and constraints. Future work could expand this scope to encompass broader visual domains, richer manipulation primitives, and interactive, multi-turn workflows. In parallel, incorporating complementary human-centered evaluation protocols and adapting our agentic framework to orchestrate a wider spectrum of backbone models and tools represent promising avenues. Collectively, these extensions will enhance the versatility and practical utility of both our benchmark and framework toward more user-aligned editing systems.

%% file: tables/appendix/image_sources.tex
\begin{table}[!htbp]
\centering
\caption{Source distribution of candidate images and final tasks in C\textsuperscript{3}-Edit Bench.}
\label{tab:supp_sources}
\small
\setlength{\tabcolsep}{2pt}
\renewcommand{\arraystretch}{1.12}
\begin{tabular*}{.90\linewidth}{@{\extracolsep{\fill}}lrr@{}}
\toprule
\textbf{Source dataset} & \textbf{Candidate images} & \textbf{Final tasks} \\
\midrule
\emph{Real-world images} & 20,500 \hphantom{0}(82.0\%) & 955 \hphantom{0}(73.5\%) \\
\quad SA-1B~\cite{kirillov2023segment} & 13,000 \hphantom{0}(52.0\%) & 773 \hphantom{0}(59.5\%) \\
\quad MS COCO~\cite{lin2014microsoft} & 3,000 \hphantom{0}(12.0\%) & 6 \hphantom{00}(0.5\%) \\
\quad OpenImages~\cite{kuznetsova2020open} & 1,875 \hphantom{00}(7.5\%) & 45 \hphantom{00}(3.5\%) \\
\quad DOCCI~\cite{onoe2024docci} & 1,875 \hphantom{00}(7.5\%) & 96 \hphantom{00}(7.4\%) \\
\quad Unsplash Lite~\cite{unsplashDataset} & 750 \hphantom{00}(3.0\%) & 35 \hphantom{00}(2.7\%) \\
\addlinespace[4.5pt]
\emph{Synthetic images} & 4,500 \hphantom{0}(18.0\%) & 345 \hphantom{0}(26.5\%) \\
\quad ShareGPT-4o-Image~\cite{chen2025sharegpt} & 2,250 \hphantom{00}(9.0\%) & 146 \hphantom{0}(11.2\%) \\
\quad OpenGPT-4o-Image~\cite{chen2025opengpt} & 2,250 \hphantom{00}(9.0\%) & 199 \hphantom{0}(15.3\%) \\
\midrule
\textbf{Total} (7 datasets) & \textbf{25,000 (100.0\%)} & \textbf{1,300 (100.0\%)} \\
\bottomrule
\end{tabular*}
\end{table}

%% file: tables/appendix/atomic_operations.tex
\begin{table}[t]
\centering
\caption{Taxonomy of atomic operation types in C\textsuperscript{3}-Edit Bench.}
\label{tab:supp_ops}
\fontsize{9}{10.6}\selectfont
\setlength{\tabcolsep}{3.5pt}
\renewcommand{\arraystretch}{1.07}
\begin{tabularx}{\linewidth}{@{}>{\raggedright\arraybackslash}p{.199\linewidth}>{\raggedright\arraybackslash}p{.31\linewidth}>{\raggedright\arraybackslash}X@{}}
\toprule
\bfseries Operation & \bfseries Definition & \bfseries Example \\
\midrule
\rowcolor{tblhead}
\multicolumn{3}{@{}l@{}}{\hspace{3pt}\strut \textbf{Existence} (3)}\\
Add & Introduce a new entity into the scene. & {\itshape Add a red backpack for the woman to carry.} \\
\addlinespace[2pt]
Remove & Eliminate a specified entity or visible element. & {\itshape Remove the car light trails.} \\
\addlinespace[2pt]
Replace & Substitute a target with another entity. & {\itshape Replace the lizard with a neon-pink tree frog.} \\
\addlinespace[2pt]
\rowcolor{tblhead}
\multicolumn{3}{@{}l@{}}{\hspace{3pt}\strut \textbf{Attribute} (7)}\\
Color Change & Alter the color of a target. & {\itshape Change the red flowers to neon blue.} \\
\addlinespace[2pt]
Material Change & Change the material of a target. & {\itshape Change the hard hat to polished copper.} \\
\addlinespace[2pt]
Texture Change & Change the surface texture or pattern. & {\itshape Change the grass texture to cracked desert mud.} \\
\addlinespace[2pt]
Action Change & Modify a subject's pose or action. & {\itshape Make the puppy stand on its hind legs.} \\
\addlinespace[2pt]
Expression Change & Change the facial expression of a person or animal. & {\itshape Change the man's expression to wide-eyed panic.} \\
\addlinespace[2pt]
Text Modification & Rewrite visible text in the image. & {\itshape Change the text to `SOLD OUT'.} \\
\addlinespace[2pt]
State Change & Alter the physical condition of a target. & {\itshape Shatter the lenses of the worker's glasses.} \\
\addlinespace[2pt]
\rowcolor{tblhead}
\multicolumn{3}{@{}l@{}}{\hspace{3pt}\strut \textbf{Spatial} (4)}\\
Move & Relocate a target to a specified position. & {\itshape Move the gold medal so it rests inside the trophy cup.} \\
\addlinespace[2pt]
Shape Change & Alter the geometric outline or form. & {\itshape Change the oval mirror into a sharp-edged octagon.} \\
\addlinespace[2pt]
Size Change & Enlarge or shrink a target. & {\itshape Enlarge the submarine to twice its current size.} \\
\addlinespace[2pt]
Rotation Change & Change orientation or rotation angle. & {\itshape Rotate the bodysuit 45 degrees clockwise.} \\
\addlinespace[2pt]
\rowcolor{tblhead}
\multicolumn{3}{@{}l@{}}{\hspace{3pt}\strut \textbf{Global} (3)}\\
Background Change & Replace or transform the scene background. & {\itshape Change the blue sky to a swirling purple galaxy.} \\
\addlinespace[2pt]
Tone Change & Adjust global lighting, color tone, or mood. & {\itshape Change the overall lighting to a foggy night.} \\
\addlinespace[2pt]
Style Change & Change artistic style or rendering medium. & {\itshape Change the overall style to a watercolor painting.} \\
\bottomrule
\end{tabularx}
\end{table}

%% file: tables/appendix/editing_constraints.tex
\begin{table}[!htbp]
\centering
\caption{Taxonomy of editing constraint types in C\textsuperscript{3}-Edit Bench.}
\label{tab:supp_constraints}
\fontsize{9}{10.6}\selectfont
\setlength{\tabcolsep}{3.5pt}
\renewcommand{\arraystretch}{1.07}
\begin{tabularx}{\linewidth}{@{}>{\raggedright\arraybackslash}p{.155\linewidth}>{\raggedright\arraybackslash}p{.405\linewidth}>{\raggedright\arraybackslash}X@{}}
\toprule
\bfseries Constraint & \bfseries Definition & \bfseries Example \\
\midrule
Attribute & Enforces a non-default appearance or state on the edited outcome. & {\itshape Change the red flowers to \textbf{neon blue}.} \\
\addlinespace[2pt]
Spatial & Specifies an exact destination, orientation, or relative layout. & {\itshape Move the gold medal so it \textbf{rests inside the trophy cup}.} \\
\addlinespace[2pt]
Quantity & Requires explicit counts, multiples, or proportions beyond default values. & {\itshape Enlarge the submarine to \textbf{twice its current size}.} \\
\addlinespace[2pt]
Context & Requires matching an attribute of another visible entity in the source image. & {\itshape Color the silver laptop to \textbf{match the color of the lipstick}.} \\
\addlinespace[2pt]
Exclusion & Preserves specific sub-parts or attributes of the target itself. & {\itshape Turn the man into a bronze statue, \textbf{leaving his hands unchanged}.} \\
\bottomrule
\end{tabularx}
\end{table}

%% file: tables/appendix/if_input_formats.tex
\begin{table}[!htbp]
\centering
\caption{Ablation of input formats for instruction-following evaluation, comparing total text input tokens and human agreement.}
\label{tab:supp_if_ablation}
\small
\setlength{\tabcolsep}{0pt}
\renewcommand{\arraystretch}{1.12}
\begin{tabular*}{.82\linewidth}{@{\extracolsep{\fill}}lcc@{}}
\toprule
\textbf{Input format} & \textbf{Total tokens} & \textbf{Agreement (\%)} \\
\midrule
\begin{tabular}[t]{@{}l@{}}Atomic instruction\\[-1pt]+ one check question\end{tabular} & 1,782.7 & \begin{tabular}[t]{@{}c@{}}\textbf{88.31}\\[-1pt]{\scriptsize($+0.19$)}\end{tabular} \\
\addlinespace[4.5pt]
\begin{tabular}[t]{@{}l@{}}Full instruction\\[-1pt]+ checklist\end{tabular} & \begin{tabular}[t]{@{}c@{}}\textbf{779.3}\\[-1pt]{\scriptsize($-56.3\%$)}\end{tabular} & 88.12 \\
\bottomrule
\end{tabular*}
\end{table}

%% file: tables/appendix/human_align_subset.tex
\begin{table}[!htbp]
\centering
\small
\setlength{\tabcolsep}{0pt}
\renewcommand{\arraystretch}{1.12}
\caption{Distribution of the human alignment evaluation subset.}
\label{tab:humanalign_distributions}
\begin{tabular*}{.89\linewidth}{@{\extracolsep{\fill}}lr lr cr@{}}
\toprule
\multicolumn{2}{c}{\textbf{Difficulty}} &
\multicolumn{2}{c}{\textbf{Human ISR}} &
\multicolumn{2}{c}{\textbf{Human TAP}} \\
\cmidrule(lr){1-2} \cmidrule(lr){3-4} \cmidrule(lr){5-6}
Level & \% & Range (\%) & \% & Score & \% \\
\midrule
Easy    & 20.0 & $[0,25]$   & 10.2 & 1--2 & 20.1 \\
Medium  & 28.0 & $(25,50]$  & 28.2 & 3    & 33.2 \\
Hard    & 27.0 & $(50,75]$  & 34.2 & 4    & 24.8 \\
Extreme & 25.0 & $(75,100]$ & 27.4 & 5    & 21.9 \\
\bottomrule
\end{tabular*}
\end{table}

%% file: main.bib
@String(CVPR= {IEEE Conf. Comput. Vis. Pattern Recog.})

@String(ICCV= {Int. Conf. Comput. Vis.})

@String(CVPR  = {CVPR})

@String(ICCV  = {ICCV})

@article{meng2021sdedit,
  title={Sdedit: Guided image synthesis and editing with stochastic differential equations},
  author={Meng, Chenlin and He, Yutong and Song, Yang and Song, Jiaming and Wu, Jiajun and Zhu, Jun-Yan and Ermon, Stefano},
  journal={arXiv preprint arXiv:2108.01073},
  year={2021}
}

@article{hertz2022prompt,
  title={Prompt-to-prompt image editing with cross attention control},
  author={Hertz, Amir and Mokady, Ron and Tenenbaum, Jay and Aberman, Kfir and Pritch, Yael and Cohen-Or, Daniel},
  journal={arXiv preprint arXiv:2208.01626},
  year={2022}
}

@inproceedings{brooks2023instructpix2pix,
  title={Instructpix2pix: Learning to follow image editing instructions},
  author={Brooks, Tim and Holynski, Aleksander and Efros, Alexei A},
  booktitle={2023 IEEE/CVF Conference on Computer Vision and Pattern Recognition (CVPR)},
  pages={18392--18402},
  year={2023},
  organization={IEEE}
}

@article{zhang2023magicbrush,
  title={Magicbrush: A manually annotated dataset for instruction-guided image editing},
  author={Zhang, Kai and Mo, Lingbo and Chen, Wenhu and Sun, Huan and Su, Yu},
  journal={Advances in neural information processing systems},
  volume={36},
  pages={31428--31449},
  year={2023}
}

@inproceedings{sheynin2024emu,
  title={Emu edit: Precise image editing via recognition and generation tasks},
  author={Sheynin, Shelly and Polyak, Adam and Singer, Uriel and Kirstain, Yuval and Zohar, Amit and Ashual, Oron and Parikh, Devi and Taigman, Yaniv},
  booktitle={2024 ieee/cvf conference on computer vision and pattern recognition (cvpr)},
  pages={8871--8879},
  year={2024},
  organization={IEEE}
}

@inproceedings{yu2025anyedit,
  title={Anyedit: Mastering unified high-quality image editing for any idea},
  author={Yu, Qifan and Chow, Wei and Yue, Zhongqi and Pan, Kaihang and Wu, Yang and Wan, Xiaoyang and Li, Juncheng and Tang, Siliang and Zhang, Hanwang and Zhuang, Yueting},
  booktitle={2025 IEEE/CVF Conference on Computer Vision and Pattern Recognition (CVPR)},
  pages={26125--26135},
  year={2025},
  organization={IEEE}
}

@article{liu2025step1x,
  title={Step1x-edit: A practical framework for general image editing},
  author={Liu, Shiyu and Han, Yucheng and Xing, Peng and Yin, Fukun and Wang, Rui and Cheng, Wei and Liao, Jiaqi and Wang, Yingming and Fu, Honghao and Han, Chunrui and others},
  journal={arXiv preprint arXiv:2504.17761},
  year={2025}
}

@inproceedings{zeng2026mira,
  title={Mira: Multimodal iterative reasoning agent for image editing},
  author={Zeng, Ziyun and Hua, Hang and Luo, Jiebo},
  booktitle={Proceedings of the IEEE/CVF Conference on Computer Vision and Pattern Recognition},
  pages={9563--9573},
  year={2026}
}

@inproceedings{zhang2026intentedit,
  title={IntentEdit: Multi-Agent Reasoning for Intent-Driven Complex Image Editing},
  author={Zhang, Yuxuan and Huang, Shijia and Wang, Liwei},
  booktitle={Proceedings of the IEEE/CVF Conference on Computer Vision and Pattern Recognition},
  pages={8776--8785},
  year={2026}
}

@inproceedings{wang2025complexbench,
  title={Complexbench-edit: Benchmarking complex instruction-driven image editing via compositional dependencies},
  author={Wang, Chenglin and Zhou, Yucheng and Wang, Qianning and Wang, Zhe and Zhang, Kai},
  booktitle={Proceedings of the 33rd ACM International Conference on Multimedia},
  pages={13391--13397},
  year={2025}
}

@inproceedings{jia2026compbench,
  title={Compbench: Benchmarking complex instruction-guided image editing},
  author={Jia, Bohan and Huang, Wenxuan and Tang, Yuntian and Qiao, Junbo and Liao, Jincheng and Cao, Shaosheng and Zhao, Fei and Feng, Zhaopeng and Gu, Zhouhong and Yin, Zhenfei and others},
  booktitle={Proceedings of the IEEE/CVF Conference on Computer Vision and Pattern Recognition},
  pages={1112--1122},
  year={2026}
}

@article{yang2025complexedit,
  title = {{Complex-Edit}: CoT-Like Instruction Generation for Complexity-Controllable Image Editing Benchmark},
  author = {Yang, Siwei and Hui, Mude and Zhao, Bingchen and Zhou, Yuyin and Ruiz, Nataniel and Xie, Cihang},
  journal = {arXiv preprint arXiv:2504.13143},
  year = {2025}
}

@article{ma2024i2ebench,
  title={I2ebench: A comprehensive benchmark for instruction-based image editing},
  author={Ma, Yiwei and Ji, Jiayi and Ye, Ke and Lin, Weihuang and Wang, Zhibin and Zheng, Yonghan and Zhou, Qiang and Sun, Xiaoshuai and Ji, Rongrong},
  journal={Advances in Neural Information Processing Systems},
  volume={37},
  pages={41494--41516},
  year={2024}
}

@article{zhao2026envisioning,
  title={Envisioning beyond the pixels: Benchmarking reasoning-informed visual editing},
  author={Zhao, Xiangyu and Zhang, Peiyuan and Tang, Kexian and Zhu, Xiaorong and Li, Hao and Chai, Wenhao and Zhang, Zicheng and Xia, Renqiu and Zhai, Guangtao and Yan, Junchi and others},
  journal={Advances in Neural Information Processing Systems},
  volume={38},
  year={2026}
}

@article{yang2026reasoning,
  title={Reasoning-Informed Visual Editing},
  author={Yang, Xue and Zhang, Peiyuan and Zhu, Yilun and Yang, Qihao and Liu, Mingxin and Zhao, Xiangyu and Fan, Ziqian and Wang, Zhaokai and Li, Yan and Yang, Yifan and others},
  journal={arXiv preprint arXiv:2610.12343},
  year={2026}
}

@article{feng2022ic9600,
  title={Ic9600: A benchmark dataset for automatic image complexity assessment},
  author={Feng, Tinglei and Zhai, Yingjie and Yang, Jufeng and Liang, Jie and Fan, Deng-Ping and Zhang, Jing and Shao, Ling and Tao, Dacheng},
  journal={IEEE Transactions on Pattern Analysis and Machine Intelligence},
  volume={45},
  number={7},
  pages={8577--8593},
  year={2022},
  publisher={IEEE}
}

@inproceedings{lin2014microsoft,
  title={Microsoft coco: Common objects in context},
  author={Lin, Tsung-Yi and Maire, Michael and Belongie, Serge and Hays, James and Perona, Pietro and Ramanan, Deva and Doll{\'a}r, Piotr and Zitnick, C Lawrence},
  booktitle={European conference on computer vision},
  pages={740--755},
  year={2014},
  organization={Springer}
}

@article{kuznetsova2020open,
  title={The open images dataset v4: Unified image classification, object detection, and visual relationship detection at scale},
  author={Kuznetsova, Alina and Rom, Hassan and Alldrin, Neil and Uijlings, Jasper and Krasin, Ivan and Pont-Tuset, Jordi and Kamali, Shahab and Popov, Stefan and Malloci, Matteo and Kolesnikov, Alexander and others},
  journal={International journal of computer vision},
  volume={128},
  number={7},
  pages={1956--1981},
  year={2020},
  publisher={Springer}
}

@inproceedings{onoe2024docci,
  title={Docci: Descriptions of connected and contrasting images},
  author={Onoe, Yasumasa and Rane, Sunayana and Berger, Zachary and Bitton, Yonatan and Cho, Jaemin and Garg, Roopal and Ku, Alexander and Parekh, Zarana and Pont-Tuset, Jordi and Tanzer, Garrett and others},
  booktitle={European Conference on Computer Vision},
  pages={291--309},
  year={2024},
  organization={Springer}
}

@inproceedings{kirillov2023segment,
  title={Segment anything},
  author={Kirillov, Alexander and Mintun, Eric and Ravi, Nikhila and Mao, Hanzi and Rolland, Chloe and Gustafson, Laura and Xiao, Tete and Whitehead, Spencer and Berg, Alexander C and Lo, Wan-Yen and others},
  booktitle={2023 IEEE/CVF international conference on computer vision (ICCV)},
  pages={3992--4003},
  year={2023},
  organization={IEEE}
}

@article{chen2025sharegpt,
  title={Sharegpt-4o-image: Aligning multimodal models with gpt-4o-level image generation},
  author={Chen, Junying and Cai, Zhenyang and Chen, Pengcheng and Chen, Shunian and Ji, Ke and Wang, Xidong and Yang, Yunjin and Wang, Benyou},
  journal={arXiv preprint arXiv:2506.18095},
  year={2025}
}

@article{chen2025opengpt,
  title={Opengpt-4o-image: A comprehensive dataset for advanced image generation and editing},
  author={Chen, Zhihong and Bai, Xuehai and Shi, Yang and Fu, Chaoyou and Zhang, Huanyu and Wang, Haotian and Sun, Xiaoyan and Zhang, Zhang and Wang, Liang and Zhang, Yuanxing and others},
  journal={arXiv preprint arXiv:2509.24900},
  year={2025}
}

@misc{google2025gemini3flash,
  author       = {{Google}},
  title        = {{Gemini 3 Flash Preview}},
  year         = {2025},
  howpublished = {Google AI for Developers},
  note         = {Large language model.
                  Model ID: gemini-3-flash-preview},
  url          = {https://ai.google.dev/gemini-api/docs/models/gemini-3-flash-preview},
  urldate      = {2026-11-06}
}

@misc{google2026gemini31pro,
  author       = {{Google}},
  title        = {{Gemini 3.1 Pro Preview}},
  year         = {2026},
  howpublished = {Google AI for Developers},
  note         = {Large language model.
                  Model ID: gemini-3.1-pro-preview},
  url          = {https://ai.google.dev/gemini-api/docs/models/gemini-3.1-pro-preview},
  urldate      = {2026-11-06}
}

@misc{googleNanoBanana,
  author       = {{Google DeepMind}},
  title        = {{Nano Banana}},
  howpublished = {Google DeepMind},
  url          = {https://deepmind.google/models/gemini-image/},
  note         = {Gemini image generation model family,
                  including Nano Banana, Nano Banana Pro,
                  Nano Banana 2, Nano Banana 2 Lite,
                  and Nano Banana 2.1.
                  Accessed: November 6, 2026}
}

@misc{unsplashDataset,
  author       = {{Unsplash}},
  title        = {{Unsplash Dataset}},
  howpublished = {Dataset},
  note         = {Version 1.4.0},
  url          = {https://unsplash.com/data},
  urldate      = {2026-11-06}
}

@misc{google_deepmind_gemini_38_flash_2026,
  author       = {{Google DeepMind}},
  title        = {{Gemini 3.8 Flash} Model Card},
  year         = {2026},
  month        = sep,
  url          = {https://deepmind.google/models/model-cards/gemini-3-8-flash/},
  note         = {Model identifier: gemini-3.8-flash}
}

@inproceedings{ravi2025sam,
  title={Sam 2: Segment anything in images and videos},
  author={Ravi, Nikhila and Gabeur, Valentin and Hu, Yuan-Ting and Hu, Ronghang and Ryali, Chaitanya and Ma, Tengyu and Khedr, Haitham and R{\"a}dle, Roman and Rolland, Chloe and Gustafson, Laura and others},
  booktitle={International Conference on Learning Representations},
  volume={2025},
  pages={28085--28128},
  year={2025}
}

@inproceedings{wang2023imagen,
  title={Imagen editor and editbench: Advancing and evaluating text-guided image inpainting},
  author={Wang, Su and Saharia, Chitwan and Montgomery, Ceslee and Pont-Tuset, Jordi and Noy, Shai and Pellegrini, Stefano and Onoe, Yasumasa and Laszlo, Sarah and Fleet, David J and Soricut, Radu and others},
  booktitle={2023 ieee/cvf conference on computer vision and pattern recognition (cvpr)},
  pages={18359--18369},
  year={2023},
  organization={IEEE}
}

@inproceedings{ku2024viescore,
  title={Viescore: Towards explainable metrics for conditional image synthesis evaluation},
  author={Ku, Max and Jiang, Dongfu and Wei, Cong and Yue, Xiang and Chen, Wenhu},
  booktitle={Proceedings of the 62nd Annual Meeting of the Association for Computational Linguistics (Volume 1: Long Papers)},
  pages={12268--12290},
  year={2024}
}

@article{wu2025qwen,
  title={{Qwen-Image} Technical Report},
  author={Wu, Chenfei and Li, Jiahao and Zhou, Jingren and Lin, Junyang and Gao, Kaiyuan and Yan, Kun and Yin, Sheng-ming and Bai, Shuai and Xu, Xiao and Chen, Yilei and others},
  journal={arXiv preprint arXiv:2508.02324},
  year={2025},
  url={https://arxiv.org/abs/2508.02324}
}

@article{cao2025hunyuanimage,
  title={{HunyuanImage 3.0} Technical Report},
  author={Cao, Siyu and Chen, Hangting and Chen, Peng and Cheng, Yiji and Cui, Yutao and Deng, Xinchi and Dong, Ying and Gong, Kipper and Gu, Tianpeng and Gu, Xiusen and others},
  journal={arXiv preprint arXiv:2509.23951},
  year={2025},
  url={https://arxiv.org/abs/2509.23951}
}

@article{song2026joyai,
  title={{JoyAI-Image}: Awaking Spatial Intelligence in Unified Multimodal Understanding and Generation},
  author={Song, Lin and Li, Wenbo and Ma, Guoqing and Tang, Wei and Wang, Bo and Zhang, Yuan and Yang, Yijun and Xiao, Yicheng and Liu, Jianhui and Zhang, Yanbing and others},
  journal={arXiv preprint arXiv:2605.04128},
  year={2026},
  url={https://arxiv.org/abs/2605.04128}
}

@article{sensenova2026sensenovau1,
  title={{SenseNova-U1}: Unifying Multimodal Understanding and Generation with {NEO-unify} Architecture},
  author={Diao, Haiwen and Wu, Penghao and Deng, Hanming and Wang, Jiahao and Bai, Shihao and Wu, Silei and Fan, Weichen and Ye, Wenjie and Tong, Wenwen and Fan, Xiangyu and others},
  journal={arXiv preprint arXiv:2605.12500},
  year={2026},
  url={https://arxiv.org/abs/2605.12500}
}

@article{chen2026boogu,
  title={{Boogu-Image-0.1}: Boosting Open Agentic Multimodal Generation via Understanding under a Minimal Budget},
  author={Chen, Guoxuan and Xiao, Chufeng and Yang, Haoran and Xie, Siyue and Huang, Binxiao and Zhang, Ming and Chau, Cheuk Him and Fu, Xinyu and Lian, Yingzhao and Li, Tom S. Y. and others},
  journal={arXiv preprint arXiv:2607.13125},
  year={2026},
  url={https://arxiv.org/abs/2607.13125}
}

@article{firered2026rededit,
  title={{FireRed-Image-Edit-1.0} Technical Report},
  author={{Super Intelligence Team}},
  journal={arXiv preprint arXiv:2602.13344},
  year={2026},
  url={https://arxiv.org/abs/2602.13344}
}

@article{LongCat-Image,
  title={{LongCat-Image} Technical Report},
  author={{Meituan LongCat Team} and Ma, Hanghang and Tan, Haoxian and Huang, Jiale and Wu, Junqiang and He, Jun-Yan and Gao, Lishuai and Xiao, Songlin and Wei, Xiaoming and Ma, Xiaoqi and Cai, Xunliang and Guan, Yayong and Hu, Jie},
  journal={arXiv preprint arXiv:2512.07584},
  year={2025},
  url={https://arxiv.org/abs/2512.07584}
}

@article{deng2025emerging,
  title={Emerging Properties in Unified Multimodal Pretraining},
  author={Deng, Chaorui and Zhu, Deyao and Li, Kunchang and Gou, Chenhui and Li, Feng and Wang, Zeyu and Zhong, Shu and Yu, Weihao and Nie, Xiaonan and Song, Ziang and Shi, Guang and Fan, Haoqi},
  journal={arXiv preprint arXiv:2505.14683},
  year={2025},
  url={https://arxiv.org/abs/2505.14683}
}

@misc{openaiGPTImage,
  author       = {{OpenAI}},
  title        = {{GPT Image}},
  howpublished = {OpenAI API Documentation},
  url          = {https://developers.openai.com/api/docs/guides/tools-image-generation},
  note         = {Image generation and editing model family,
                  including GPT Image 2 and GPT Image 1.5.
                  Accessed: November 9, 2026}
}

@misc{qwen2026image3,
  author       = {{Qwen Team}},
  title        = {{Qwen-Image-3.0}: Rich Content, Authentic Details, Deep Knowledge},
  year         = {2026},
  howpublished = {Qwen},
  url          = {https://qwen.ai/blog?id=qwen-image-3.0},
  note         = {Image generation and editing model.
                  Accessed: November 9, 2026}
}

@misc{qwen2026image21,
  author       = {{Qwen Team}},
  title        = {{Qwen-Image-2.1}: Compact, Efficient, and Unified Image Creation},
  year         = {2026},
  howpublished = {Qwen},
  url          = {https://qwen.ai/blog?id=qwen-image-2.1},
  note         = {Unified image generation and editing model.
                  Accessed: November 9, 2026}
}

@misc{bytedanceSeedream5,
  author       = {{ByteDance Seed Team}},
  title        = {{Seedream 5.0 Lite}},
  year         = {2026},
  howpublished = {ByteDance Seed},
  url          = {https://seed.bytedance.com/en/blog/deeper-thinking-more-accurate-generation-introducing-seedream-5-0-lite},
  note         = {Image generation and editing model.
                  Accessed: November 9, 2026}
}

@misc{tencentHyImage35,
  author       = {{Tencent Hunyuan}},
  title        = {{Hy Image 3.5 Preview}},
  year         = {2026},
  howpublished = {Tencent Cloud},
  url          = {https://cloud.tencent.com/developer/article/2749902},
  note         = {Image generation and editing model.
                  Accessed: November 9, 2026}
}

@misc{blackForestLabsFlux2,
  author       = {{Black Forest Labs}},
  title        = {{FLUX.2}},
  howpublished = {Black Forest Labs},
  url          = {https://bfl.ai/models/flux-2},
  note         = {Image generation and editing model family,
                  including FLUX.2 [pro] and FLUX.2 [dev].
                  Accessed: November 9, 2026}
}

@article{shen2026imagagent,
  title={IMAGAgent: Orchestrating Multi-Turn Image Editing via Constraint-Aware Planning and Reflection},
  author={Shen, Fei and Xie, Chengyu and Wang, Lihong and Zhang, Zhanyi and Jiang, Xin and Du, Xiaoyu and Tang, Jinhui},
  journal={arXiv preprint arXiv:2603.29602},
  year={2026}
}

@article{li2025editthinker,
  title={Editthinker: Unlocking iterative reasoning for any image editor},
  author={Li, Hongyu and Zhang, Manyuan and Zheng, Dian and Guo, Ziyu and Jia, Yimeng and Feng, Kaituo and Yu, Hao and Liu, Yexin and Feng, Yan and Pei, Peng and others},
  journal={arXiv preprint arXiv:2512.05965},
  year={2025}
}

@article{zhao2026trust,
  title={Trust your critic: Robust reward modeling and reinforcement learning for faithful image editing and generation},
  author={Zhao, Xiangyu and Zhang, Peiyuan and Lin, Junming and Liang, Tianhao and Duan, Yuchen and Ding, Shengyuan and Tian, Changyao and Zang, Yuhang and Yan, Junchi and Yang, Xue},
  journal={arXiv preprint arXiv:2603.12247},
  year={2026}
}

@inproceedings{ju2024pnp,
  title={Pnp inversion: Boosting diffusion-based editing with 3 lines of code},
  author={Ju, Xuan and Zeng, Ailing and Bian, Yuxuan and Liu, Shaoteng and Xu, Qiang},
  booktitle={International Conference on Learning Representations},
  volume={2024},
  pages={23395--23422},
  year={2024}
}

@article{zhang2026firm,
  title={FIRM-Video: Check Before You Score for Reliable Text-to-Video Reward Modeling},
  author={Zhang, Peiyuan and Zhao, Xiangyu and Liu, Hongbo and Hu, Xiaoxing and Liu, Mingxin and Ma, Shuran and Shen, Yunhang and Hu, Jian and Gao, Haihan and Cao, Haoyu and others},
  journal={arXiv preprint arXiv:2608.21839},
  year={2026}
}
